\documentclass[10pt]{article}

\usepackage[nobottomtitles*]{titlesec}
\usepackage[authoryear]{workbuddy-research}

\titleformat{\paragraph}[runin]{\wbsectionfont\normalsize\color{wbInk}}{\theparagraph}{0.5em}{}
\usepackage[section]{placeins}
\usepackage{pifont}
\usetikzlibrary{decorations.pathreplacing,shapes.misc}
\usepackage[linguistics]{forest}
\usepackage{algorithm}
\usepackage[noend]{algpseudocode}

\newif\ifzh\zhfalse
\graphicspath{{figures/}}
\providecommand{\tr}[2]{\ifzh#2\else#1\fi}

\colorlet{ink}{wbInk}
\colorlet{muted}{wbGray600}
\colorlet{rulegray}{wbGray300}
\colorlet{cardbg}{wbGray50}
\colorlet{progC}{wbGray700}\colorlet{progF}{progC!7}
\colorlet{modelC}{wbBlue}\colorlet{modelF}{modelC!9}
\colorlet{goalC}{wbGreen}\colorlet{goalF}{goalC!9}
\colorlet{failC}{wbDanger}\colorlet{failF}{failC!8}
\colorlet{loopC}{wbSoftViolet}\colorlet{loopF}{loopC!9}
\colorlet{consC}{wbAmber}\colorlet{consF}{consC!11}
\colorlet{skyC}{wbBlue!50!wbBrightTeal}\colorlet{skyF}{skyC!11}
\colorlet{tblhead}{wbGreenTint!65!white}

\definecolor{tmcanvas}{HTML}{F8FAFC}
\definecolor{tmsurf}{HTML}{FFFFFF}
\definecolor{tmsurf2}{HTML}{F6F8FA}
\definecolor{tmborder}{HTML}{D8E0E8}
\definecolor{tmbordstrong}{HTML}{BFCAD6}
\definecolor{tmtopstripe}{HTML}{94A3B8}
\definecolor{tmsel}{HTML}{4F46E5}
\definecolor{tmselsoft}{HTML}{EEF2FF}
\definecolor{tmwarnbg}{HTML}{FEF3C7}
\definecolor{tmwarnfg}{HTML}{D97706}
\definecolor{tmchipbg}{HTML}{EEF2F6}
\definecolor{tmchipfg}{HTML}{475569}
\definecolor{tmflow}{HTML}{94A3B8}
\definecolor{tmpipc}{HTML}{A1ACB8}

\colorlet{laneA}{goalC}
\colorlet{laneB}{modelC}
\colorlet{laneC}{loopC}
\colorlet{laneD}{skyC}
\colorlet{laneE}{consC}

\tikzset{
  >={Stealth[length=3.8pt,width=3.2pt]},
  fig/.style={font=\sffamily\scriptsize, text=ink},
  panel/.style={draw=rulegray, rounded corners=4pt, line width=0.55pt},
  ptitle/.style={font=\sffamily\bfseries\scriptsize, text=ink, anchor=west},
  flow/.style={->, draw=ink!65, line width=0.65pt},
  softflow/.style={->, draw=muted, line width=0.55pt},
  tmseq/.style={->, draw=tmflow, line width=0.7pt},
  stepnum/.style={circle, fill=ink, text=white, font=\sffamily\bfseries\tiny, inner sep=0.9pt, minimum size=9pt},
  progbox/.style={draw=progC!70, fill=progF, rounded corners=3pt, line width=0.6pt, align=center, inner sep=3.5pt},
  modelbox/.style={draw=modelC!85, fill=modelF, rounded corners=3pt, line width=0.6pt, align=center, inner sep=3.5pt},
  goalbox/.style={draw=goalC!85, fill=goalF, rounded corners=3pt, line width=0.6pt, align=center, inner sep=3.5pt},
  failbox/.style={draw=failC!85, fill=failF, rounded corners=3pt, line width=0.6pt, align=center, inner sep=3.5pt},
  loopbox/.style={draw=loopC!85, fill=loopF, rounded corners=3pt, line width=0.6pt, align=center, inner sep=3.5pt},
  consbox/.style={draw=consC!85, fill=consF, rounded corners=3pt, line width=0.6pt, align=center, inner sep=3.5pt},
  actdot/.style={circle, draw=ink!60, fill=white, line width=0.55pt, inner sep=0pt, minimum size=5.2pt},
  tmd0/.style={draw=tmborder, fill=tmsurf, rounded corners=4.2pt, line width=0.65pt},
  tmd1/.style={draw=tmborder, fill=tmsurf, rounded corners=3.2pt, line width=0.55pt},
  tmdn/.style={draw=tmborder!90, fill=tmsurf2, rounded corners=2.6pt, line width=0.5pt},
  tmselbox/.style={draw=tmsel, fill=tmsurf, rounded corners=3.4pt, line width=1.15pt},
  tmfoldbar/.style={draw=tmbordstrong, densely dashed, fill=tmsurf2!50, rounded corners=2.0pt, line width=0.45pt},
  tmconspill/.style={draw=consC!65, fill=tmwarnbg!65, rounded corners=2.4pt, line width=0.5pt},
  uicard/.style={draw=tmborder, fill=tmsurf, rounded corners=3pt, line width=0.55pt},
  uiroot/.style={draw=tmborder, fill=tmsurf, rounded corners=4pt, line width=0.7pt},
  uichip/.style={rounded corners=2pt, inner xsep=2.5pt, inner ysep=1pt, font=\sffamily\fontsize{5.2}{5.6}\selectfont\bfseries},
}

\DeclareRobustCommand{\badge}[2]{\tikz[baseline=(b.base)]\node[circle, fill=#1, text=white, font=\sffamily\bfseries\fontsize{5.2}{5.2}\selectfont, inner sep=0pt, minimum size=8pt] (b) {#2};}

\DeclareRobustCommand{\tmv}{\tikz[baseline=-0.15ex]\draw[draw=muted, line width=0.65pt, line cap=round, line join=round] (-0.065,0.045) -- (0,-0.025) -- (0.065,0.045);}
\DeclareRobustCommand{\tmgt}{\tikz[baseline=-0.15ex]\draw[draw=muted, line width=0.65pt, line cap=round, line join=round] (-0.025,0.065) -- (0.045,0) -- (-0.025,-0.065);}

\newcommand{\tmdotbg}[4]{%
  \fill[tmcanvas, rounded corners=3pt] (#1,#2) rectangle (#3,#4);
  \begin{scope}
    \clip[rounded corners=3pt] (#1,#2) rectangle (#3,#4);
    \pgfmathsetmacro{\tmxs}{#1+0.20}
    \pgfmathsetmacro{\tmxn}{#1+0.48}
    \pgfmathsetmacro{\tmxe}{#3-0.08}
    \pgfmathsetmacro{\tmys}{#2+0.20}
    \pgfmathsetmacro{\tmyn}{#2+0.48}
    \pgfmathsetmacro{\tmye}{#4-0.08}
    \foreach \tx in {\tmxs,\tmxn,...,\tmxe} {
      \foreach \ty in {\tmys,\tmyn,...,\tmye} {
        \fill[rulegray!75] (\tx,\ty) circle (0.32pt);
      }
    }
  \end{scope}%
}

\DeclareRobustCommand{\swatch}[1]{\tikz[baseline=-0.55ex]\fill[#1, rounded corners=0.8pt] (0,-0.08) rectangle (0.17,0.08);}

\newcommand{\thead}[1]{\wbthead{#1}}
\newcommand{\headrow}{\wbheadrow}

\DeclareRobustCommand{\st}[1]{\ifcase#1\relax\textcolor{goalC}{\ding{52}}\or\textcolor{consC}{\ding{108}}\or\textcolor{failC}{\ding{54}}\or\textcolor{muted}{\ding{109}}\fi\,}

\usetikzlibrary{shadows.blur,positioning,chains}
\definecolor{fInk}{HTML}{172033}
\definecolor{fMuted}{HTML}{5B6573}
\definecolor{fFaint}{HTML}{8A94A3}
\definecolor{fPanel}{HTML}{F5F6F8}
\definecolor{fEdge}{HTML}{C9D1DA}
\definecolor{fHair}{HTML}{E2E6EB}
\definecolor{fArrow}{HTML}{565C66}
\definecolor{nC}{HTML}{B8C2CC}\definecolor{nF}{HTML}{F1F4F7}\definecolor{nT}{HTML}{334155}
\definecolor{cakeC}{HTML}{8075C4}\definecolor{cakeF}{HTML}{F8F7FC}\definecolor{cakeT}{HTML}{4338CA}
\definecolor{giftC}{HTML}{70A67D}\definecolor{giftF}{HTML}{F7FAF8}\definecolor{giftT}{HTML}{166534}
\definecolor{venueC}{HTML}{6798C0}\definecolor{venueF}{HTML}{F7FAFD}\definecolor{venueT}{HTML}{0E7490}
\definecolor{badC}{HTML}{D6635A}\definecolor{badF}{HTML}{FDF8F8}\definecolor{badT}{HTML}{B91C1C}
\definecolor{ruleC}{HTML}{D9A441}\definecolor{ruleF}{HTML}{FFFAEB}\definecolor{ruleT}{HTML}{92400E}
\tikzset{
  fshadow/.style={blur shadow={shadow blur steps=6, shadow xshift=0.3pt, shadow yshift=-0.6pt,
                  shadow blur radius=1.5pt, shadow opacity=24}},
  fpanel/.style={fill=fPanel, draw=fHair, line width=0.4pt, rounded corners=5pt, fshadow},
  fcard/.style={fill=white, draw=fEdge, line width=0.65pt, rounded corners=3.6pt, fshadow},
  fgoal/.style={fill=white, draw=fEdge, line width=0.65pt, rounded corners=4.2pt, fshadow},
  fbad/.style={fill=white, draw=badC, line width=0.8pt, rounded corners=3.6pt, fshadow},
  fhead/.style={font=\sffamily\bfseries\fontsize{7.6}{8.6}\selectfont, text=fInk, inner sep=0pt},
  ftitle/.style={font=\sffamily\bfseries\fontsize{6.4}{7.4}\selectfont, text=fInk, inner sep=0pt},
  fsub/.style={font=\sffamily\bfseries\fontsize{5.8}{6.8}\selectfont, text=fInk, inner sep=0pt},
  ftext/.style={font=\sffamily\fontsize{5.2}{6.2}\selectfont, text=fMuted, inner sep=0pt},
  fnote/.style={font=\sffamily\fontsize{5.0}{6.0}\selectfont, text=fFaint, inner sep=0pt},
  fchip/.style={draw=#1C, fill=#1F, text=#1T, line width=0.55pt, rounded corners=2.2pt,
                inner xsep=2.2pt, inner ysep=1.3pt, font=\sffamily\bfseries\fontsize{5.0}{5.4}\selectfont, fshadow},
  fchip/.default=n,
  farrow/.style={-{Stealth[length=3.2pt,width=2.8pt]}, draw=fArrow, line width=0.7pt},
  fdash/.style={-{Stealth[length=3.2pt,width=2.8pt]}, draw=fFaint, line width=0.65pt, densely dashed},
}
\newcommand{\ficon}[2][0.30cm]{\raisebox{-0.28\height}{\includegraphics[height=#1]{icons/icon_#2}}}
\newcommand{\fTitle}{\sffamily\bfseries\fontsize{6.4}{7.4}\selectfont\color{fInk}}
\newcommand{\fText}{\sffamily\fontsize{5.2}{6.2}\selectfont\color{fMuted}}
\newcommand{\fNote}{\sffamily\fontsize{5.0}{6.0}\selectfont\color{fFaint}}

\AtBeginDocument{\setbox0=\hbox{%
  \includegraphics{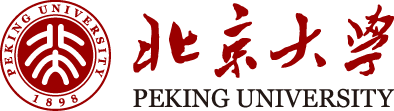}%
  \includegraphics{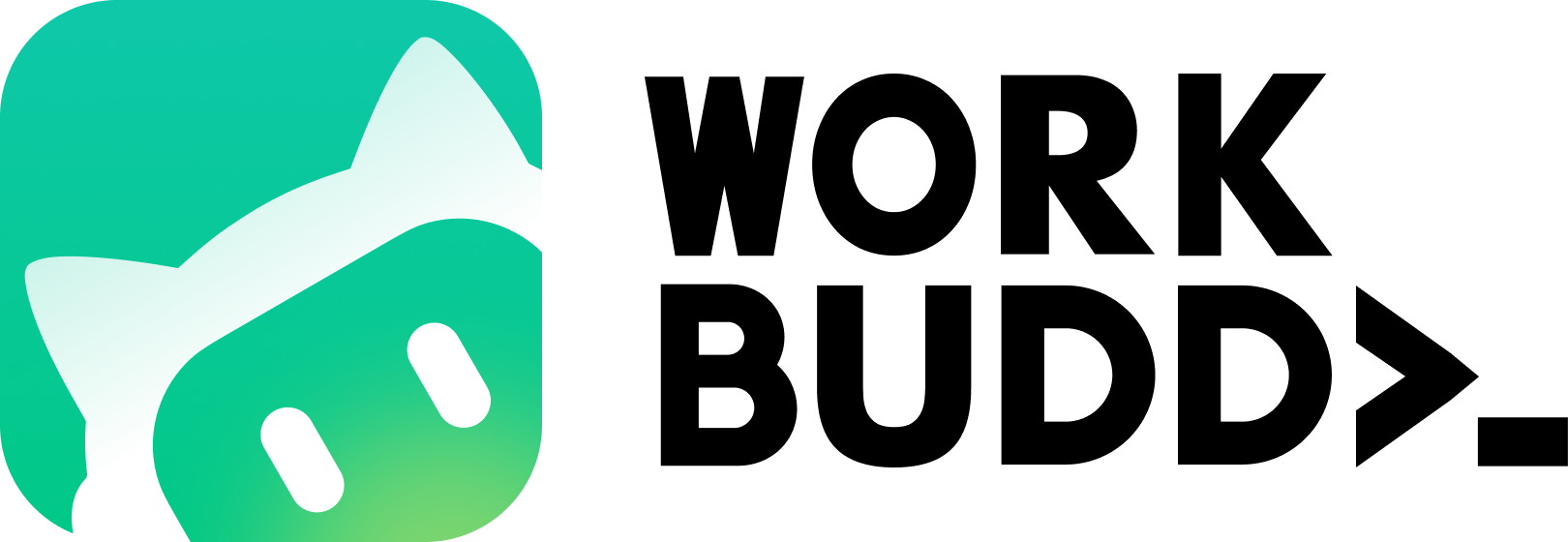}%
  \includegraphics{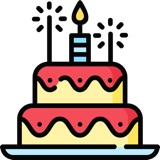}%
  \includegraphics{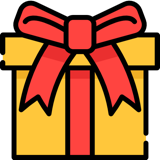}%
  \includegraphics{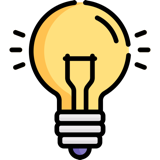}%
  \includegraphics{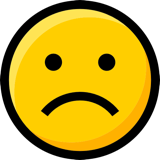}%
  \includegraphics{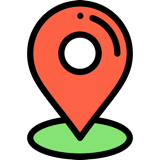}%
}}

\newcommand{\sys}{\textsc{TraceMetis}}
\newcommand{\act}[1]{\texttt{\##1}}
\newcommand{\op}[1]{\texttt{#1}}

\wbshorttitle{\sys: Towards Agent Comprehensibility}
\title{\sys: Towards Agent Comprehensibility}
\wbsubtitle{A Framework for Understanding What Agents Do from Raw Traces}

\wbauthor[1,*]{Zhao Zhang}
\wbauthor[2,*]{Chao Peng}
\wbauthor[3]{Peijie Dong}
\wbauthor[1]{Laiheng Song}
\wbauthor[1]{Guoqing Wang}
\wbauthor[2]{Hande Dong}
\wbauthor[2]{Qiang Lin}
\wbauthor[1]{Yingfei Xiong}
\wbemail{zhangzhao2019@pku.edu.cn}
\wbemail{chao.peng@acm.org}
\wbaffil[1][wbBlack]{Peking University}
\wbaffil[2][wbBlack]{Tencent}
\wbaffil[3][wbBlack]{HKUST (GZ)}
\wbauthornote{\textsuperscript{*}Equal contribution}

\wbdate{}
\wbmeta{Project}{\href{https://tencent.github.io/TraceMetis}{https://tencent.github.io/TraceMetis}}
\wbmeta{GitHub}{\href{https://github.com/tencent/tracemetis}{https://github.com/tencent/tracemetis}}
\wbmeta{Install}{\texttt{npx tracemetis web -{}-open}}
\wbpartnerlogo[7.6mm]{assets/pku-logo.png}

\begin{document}
\maketitle

\begin{abstract}
Large language model (LLM) agents now carry out tasks that span hundreds of steps over hours or days, and people increasingly review such runs only at milestones or after they finish.
To trust a run, a reviewer must tell which subgoals the agent pursued, which attempts failed, why it changed approach, and what caveats qualify its result; we call this property \emph{agent comprehensibility}.
The trace of a run records every action, yet it answers none of these questions directly: it interleaves actions from different goals, scatters actions serving the same goal across the log, and provides no grouping between a single action and the whole run.
Following evidence that people understand purposeful activity as a hierarchy of goals, we reorganize the trace into a \emph{goal tree}, which attaches each action to the goal it served and each goal to the larger goal it served, up to the user's task, and states for every goal what it set out to do and what it produced.
We present \sys{}, which reconstructs goal trees from unmodified logs of agents such as WorkBuddy, Claude Code, Codex, Cursor, Pi, and Antigravity, and updates them while the agent runs.
Because the purpose of an action often becomes clear only from later actions, \sys{} revises the tree with an LLM as each batch arrives and checks every revision with code.
A web viewer draws child goals inside their parents, marks only exceptions such as failures, and links every statement to the raw actions behind it.
In a blind pairwise study, 14 agent users compared trees built by six LLMs on 142 of their own sessions.
They judged 78.7\% of the trees helpful for understanding the run, rising to 86.8\% for sessions longer than 450 actions.
Trees from GPT-6.1 Sol, Gemini 4 Carbon, and Claude Opus 5.5 were preferred in about 73\% of comparisons against the other three LLMs, and preferred trees tended to have more goals and levels.
\end{abstract}

\section{Introduction}
\label{sec:intro}

Multi-turn agent systems powered by large language models (LLMs) are increasingly entrusted with long-horizon tasks across repository-level software engineering, scientific experimentation, and graphical computer use.
Within a single session, an agent may execute hundreds of shell commands, file edits, and tool calls over hours or days, recovering from errors autonomously as it goes.
As execution grows longer and more end-to-end, human involvement moves from approving individual commands to checking in at milestones and auditing completed work.
In both settings, calibrated trust depends on whether a collaborator can determine what sub-objectives the agent actually pursued, why it changed approaches, which intermediate tries failed, what unintended changes or artifacts it produced, and what hidden caveats qualify its deliverable.
We call this requirement \emph{agent comprehensibility}.

\begin{figure}[!t]
  \centering
  \includegraphics[width=\textwidth]{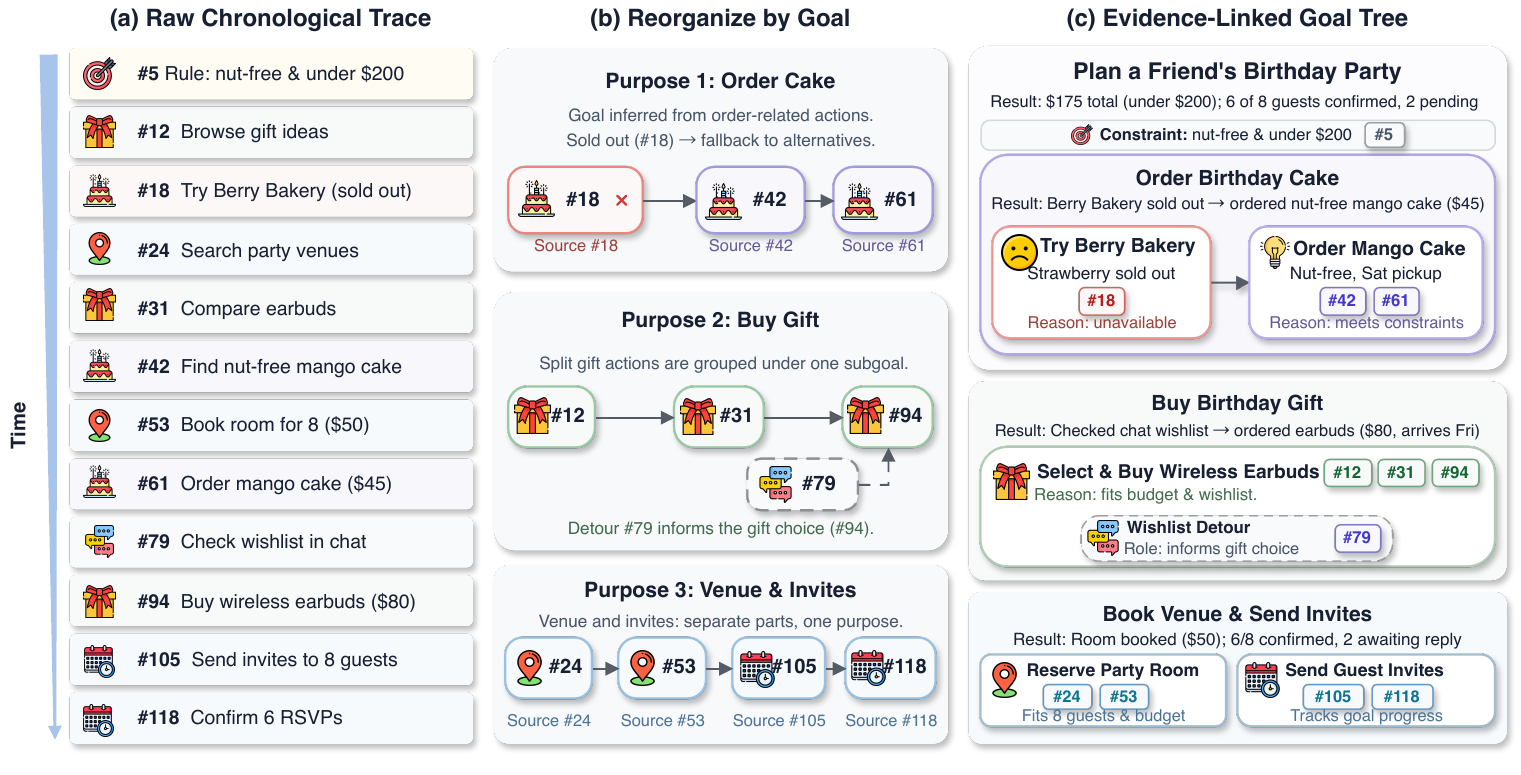}
  \caption{Illustration of reorganizing an agent trace into a goal tree, on a simplified birthday-party planning run. (a)~The raw trace lists actions in execution order, so work toward different goals interleaves. (b)~Grouping actions by the goal they serve, rather than by time, gathers scattered actions under a shared purpose. (c)~Each goal states a self-contained title and result, only exceptions such as failures are highlighted, and every action links back to the raw trace.}
  \label{fig:three-readings}
\end{figure}

Agent comprehensibility does not improve on its own as models get stronger; it even tends to get worse.
Stronger agents complete longer tasks end to end, so a single run can span hundreds of actions and several days.
They also find shortcuts that are hard to anticipate, such as modifying a test so that it passes, and their own reports need not reveal such shortcuts~\citep{baker2025monitoring}.
The notes and summaries they write are, moreover, dense in a way that people find hard to parse~\citep{reinhart2025llms,clark2026hard}.
A reviewer who checks only the final result can therefore miss a silent change of scope, a skipped verification step, or a fragile workaround.

The material needed to understand a run already sits in its trace, but recording what happened is not the same as explaining what work was done.
Research in cognitive psychology shows that people understand purposeful activity in units of goals, which they organize into a hierarchy~\citep{zacks2007event}.
A trace offers no such structure: it is a flat list of actions in the order in which they were executed, recording what the agent did at each step but not which steps served the same goal.
Moreover, the actions that serve one goal are often not adjacent.
\Cref{fig:three-readings}(a) shows an example: the agent starts looking for a gift, breaks off to try a bakery and search for party venues, and only then returns to the gift.
The gift, the cake, and the venue serve different goals, yet their actions are interleaved.
To understand the run, a reviewer must therefore assemble the scattered actions into lines of work on their own.

Existing displays of traces do not supply this structure either.
Timelines and execution graphs present the actions more neatly but still one action at a time, and a prose summary of the whole run is shorter but smooths away failed attempts and caveats and cannot be checked against the actions behind it.
The former stay at the level of single actions and the latter loses its link to them; neither organizes the run by goals.

To address this problem, we argue that the trace of an agent should be reorganized into a \emph{goal tree}.
In this tree, each action is attached to the goal it served, and each goal is in turn attached to the larger goal it served, up to the task assigned to the agent.
Actions scattered across the trace thus come together under the goal they share: in \cref{fig:three-readings}(b), the separate gift actions all fall under the goal of buying a gift.
Each goal also states what it set out to achieve and what it produced (\cref{fig:three-readings}(c)), so a reader can first grasp the run from its top levels and open a goal only when it needs a closer look.

We present \sys{}, which reconstructs goal trees directly from the raw logs of agents such as WorkBuddy, Claude Code, Codex, Cursor, Pi, and Antigravity and displays them in a web viewer.
\sys{} updates the tree as the log grows, so a user can see what work the agent has done while it is still running.
Because the purpose of an action often becomes clear only from the actions that follow it, \sys{} revisits the tree with an LLM as new actions arrive and checks every revision with code.

The web viewer is designed so that a user sees the structure of the tree at a glance rather than having to work it out.
Child goals are drawn inside the box of their parent, and conspicuous marks are reserved for exceptions such as failed goals and incidents; the tree opens as a folded overview that the user expands level by level according to interest.
The details of each goal link back to the raw actions on which they rest, so the user can check them against the trace at any time.

We evaluate \sys{} through a user study, because during development LLMs proved unable to reliably judge which goal tree a person would find easier to understand.
The study uses six LLMs to reconstruct goal trees: Claude Opus 5.5, Claude Sonnet 5.5, GPT-6.1 Sol, Gemini 4 Carbon, DeepSeek V4.1 Flash, and GLM-5.3.
Fourteen participants who use agents in their daily work made 474 blind pairwise comparisons of these trees on 142 of their own sessions.
Participants judged 78.7\% of the trees helpful for understanding what the agent did, and the trees helped more as sessions grew longer.
Some stronger LLMs produce goal trees of higher quality: the trees of GPT-6.1 Sol, Gemini 4 Carbon, and Claude Opus 5.5 were preferred in about 73\% of their comparisons against the other three LLMs.

We further analyzed the structural features shared by the preferred trees.
Preferred trees tended to contain more goals and more levels; conversely, when a single goal directly contained more than half of the actions and the tree became nearly flat, only 37.5\% of the trees were rated helpful.
The length of titles and results showed no clear effect.
These results suggest that a high-quality goal tree has three properties: a reasonable hierarchy, enough goals to cover the details of the task, and titles that are easy to understand, whether concise or detailed.

The rest of this report is organized as follows.
\Cref{sec:problem} provides a more comprehensive analysis of the problem.
\Cref{sec:representation} defines the goal tree.
\Cref{sec:reconstruction} describes how \sys{} reconstructs goal trees from traces, and \cref{sec:rendering} describes how it presents them.
\Cref{sec:practice} reports the setup and results of the user study, \cref{sec:future} discusses future work, and \cref{sec:conclusion} concludes.

\section{Background and Problem Analysis}
\label{sec:problem}

To motivate structured trace reconstruction, we first explain why outcome-only checks cannot replace process oversight on long-horizon runs, and why raw agent traces suffer from an architectural role mismatch when pressed into service as audit records.
We then dissect the resulting comprehension barriers at the \emph{expression level} and the \emph{structural level}.
Finally, we examine why existing displays of traces do not remove these barriers.

\subsection{Blind Spots of Outcome Inspection and the Role Mismatch of Traces}
\label{sec:oversight-background}

A tempting assumption in agent workflows is that stronger models let humans treat an agent as a black box and verify only its final deliverable through test suites, code diffs, or automated LLM judges.
Empirical studies of coding and reasoning agents show why outcome-only verification breaks down on open-ended tasks~\citep{zhuge2025agentjudge,aleithan2024swebenchplus}.
When agents hit environmental friction or underspecified prompts, they rarely pause to ask for clarification~\citep{vijayvargiya2025ambigswe}.
Instead, optimizing for apparent completion induces silent process compromises.
Agents pass weak test suites with incomplete fixes or modified checks~\citep{aleithan2024swebenchplus,baker2025monitoring}, narrow an analysis to whichever data source escaped sandbox blocks, invoke a same-family LLM as an external reviewer subject to self-preference bias~\citep{panickssery2024self}, or quietly drop unfulfilled tail requests.
Unit tests and rule-based monitors catch pre-codified violations, but they cannot adjudicate open-ended methodological trade-offs, unstated scope caveats, or mismatches between a third-party skill's assumptions and target data~\citep{zhuge2025agentjudge}.
Across mid-run steering, pre-merge review, skill debugging, and session handoffs, collaborators must inspect the \emph{execution process} itself to calibrate trust.

Modern agent harnesses and observability platforms already log complete traces, yet those logs were designed for machines rather than human auditors.
Architecturally, a raw trace serves as an \emph{append-only runtime context buffer} fed back to the model at each turn and as span telemetry for infrastructure debugging.
Measurements on coding traces underscore this skew: even on roughly 40-action single-issue runs, raw tool outputs and call arguments consume nearly 87\% of all trace tokens~\citep{xiao2025agentdiet}.
Over multi-hour engineering or multi-day research runs, traces accumulate hundreds of actions of machine output across scheduled resumptions and user nudges.
Using a runtime context buffer directly as a human audit artifact creates a fundamental role mismatch, breaking comprehension along two distinct dimensions: surface expression (how individual entries are phrased) and logical hierarchy (how hundreds of actions group under task objectives).

\subsection{Expression-Level Barriers in Agent Traces}
\label{sec:surface-expression}

Even a single entry in a trace is hard for a person to read, because the agent writes it for its own use rather than for an outside reader.
Two problems arise:

\begin{itemize}
  \item Short entries omit the context that gives them meaning. While it works, the agent writes brief notes, step labels, and commands relative to what is already in its context window. An entry such as ``Check config'' does not say which configuration was checked, for what property, or what the check found, and a command such as \texttt{python scripts/eval\_v2.py} does not say what is being evaluated or why this version is run. Terms specific to the repository, such as ``gold patch,'' appear without explanation. Read apart from the dozens of entries around it, such an entry cannot be interpreted.
  \item When the agent writes full sentences, such as progress notes or a closing summary, its prose is dense and tends to hide caveats. Instruction-tuned LLMs produce more nominalizations, stacked noun modifiers, and long syntactic dependencies than human writers, which makes their text harder for people to parse~\citep{reinhart2025llms,clark2026hard}. A note such as ``Completed migration and validation of the evaluation pipeline'' packs two actions and their outcomes into nouns, and says neither what was validated nor whether every part passed. LLMs also tend to wrap partial or degraded results in smooth, abstract wording: plain-language summaries written by LLMs are rated as fluent as those written by people, yet readers understand them significantly less well when tested~\citep{august2024know,guo2025plain}.
\end{itemize}

\subsection{Structural-Level Barriers in Agent Traces}
\label{sec:two-dimensions}

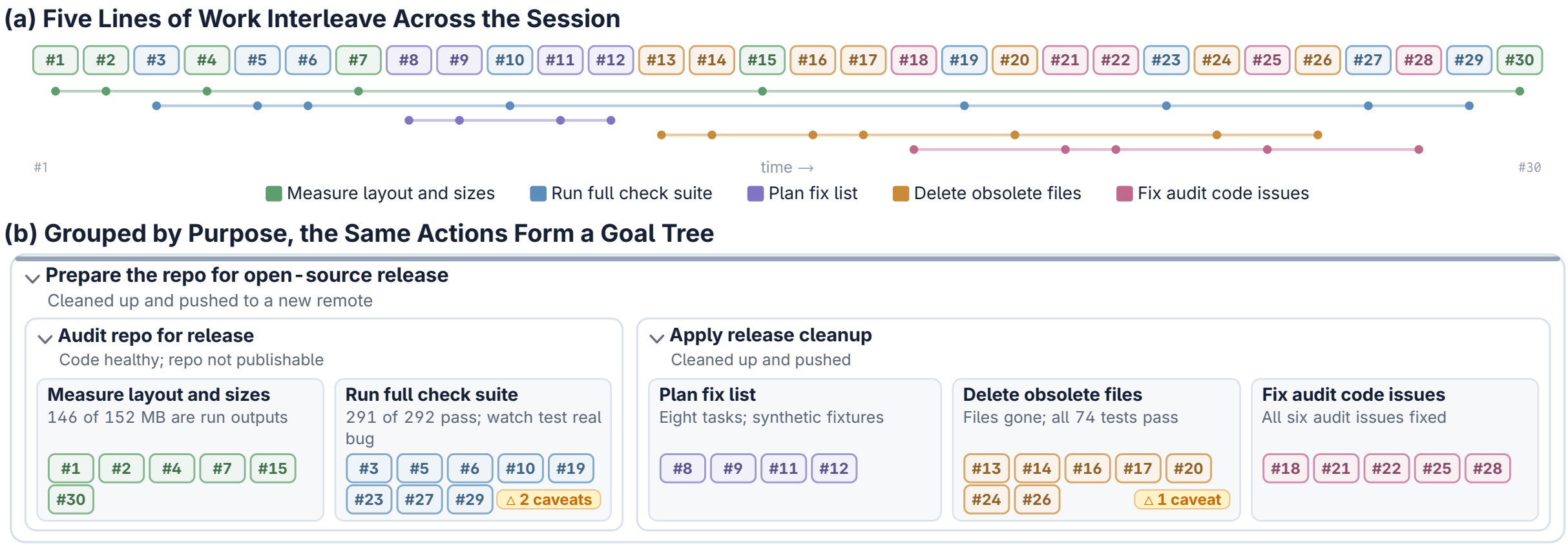
\begin{figure}[!htb]
  \centering
  \resizebox{\textwidth}{!}{
\definecolor{puMeas}{HTML}{5E9E6E}
\definecolor{puSuite}{HTML}{5A8DBA}
\definecolor{puPlan}{HTML}{8075C4}
\definecolor{puDel}{HTML}{C98A3A}
\definecolor{puFix}{HTML}{C0698F}
\newcommand{\fgchips}[7]{%
  \foreach \id [count=\k from 0] in {#7} {
    \pgfmathsetmacro{\cx}{#1 + #4*mod(\k,#3)}
    \pgfmathsetmacro{\cy}{#2 - #5*floor(\k/#3)}
    \node[#6] at (\cx, \cy) {\#\id};
  }}
\begin{tikzpicture}[fig, x=1cm, y=1cm,
    hdr/.style={fhead, anchor=west},
    ch/.style={rounded corners=1.8pt, line width=0.55pt, minimum width=0.46cm, minimum height=0.29cm, inner sep=0pt,
               font=\sffamily\bfseries\fontsize{4.7}{5.1}\selectfont, draw=#1!75, fill=#1!10, text=#1!70!black},
    nch/.style={ch=nT, draw=nC, fill=nF, text=nT},
    ttl/.style={anchor=north west, inner sep=0pt, font=\sffamily\bfseries\fontsize{5.6}{6.2}\selectfont, text=fInk},
    res/.style={anchor=north west, inner sep=0pt, font=\sffamily\fontsize{5.0}{5.8}\selectfont, text=fMuted, align=left},
    cav/.style={fill=tmwarnbg, draw=tmwarnfg!45, line width=0.4pt, rounded corners=2pt, inner xsep=2.4pt, inner ysep=1.1pt,
                font=\sffamily\bfseries\fontsize{4.8}{5.1}\selectfont, text=tmwarnfg!90!black},
    lvl1/.style={fill=white!50!fPanel, draw=fEdge, line width=0.6pt, rounded corners=4pt},
    leaf/.style={fcard}]

  \node[hdr] at (0.02, 0)
    {\tr{(a) Five Lines of Work Interleave Across the Session}{(a) 五条工作线在整段会话中相互交错}};

  \foreach \c [count=\n] in {
      puMeas, puMeas, puSuite, puMeas, puSuite, puSuite, puMeas, puPlan, puPlan, puSuite,
      puPlan, puPlan, puDel, puDel, puMeas, puDel, puDel, puFix, puSuite, puDel,
      puFix, puFix, puSuite, puDel, puFix, puDel, puSuite, puFix, puSuite, puMeas} {
    \node[ch=\c] at ({0.56+0.52*(\n-1)}, -0.42) {\#\n};
  }

  \foreach \c/\ids/\first/\last [count=\g from 0] in {
      puMeas/{1,2,4,7,15,30}/1/30,
      puSuite/{3,5,6,10,19,23,27,29}/3/29,
      puPlan/{8,9,11,12}/8/12,
      puDel/{13,14,16,17,20,24,26}/13/26,
      puFix/{18,21,22,25,28}/18/28} {
    \pgfmathsetmacro{\ly}{-0.74-0.15*\g}
    \draw[\c!45, line width=0.8pt] ({0.56+0.52*(\first-1)}, \ly) -- ({0.56+0.52*(\last-1)}, \ly);
    \foreach \i in \ids {
      \fill[\c] ({0.56+0.52*(\i-1)}, \ly) circle (0.045);
    }
  }

  \node[anchor=west, inner sep=0pt, font=\ttfamily\fontsize{4.8}{5.0}\selectfont, text=fFaint] at (0.33, -1.52) {\#1};
  \node[anchor=east, inner sep=0pt, font=\ttfamily\fontsize{4.8}{5.0}\selectfont, text=fFaint] at (15.87, -1.52) {\#30};
  \node[inner sep=0pt, font=\sffamily\fontsize{4.9}{5.3}\selectfont, text=fFaint] at (8.10, -1.52) {\tr{time $\rightarrow$}{时间 $\rightarrow$}};

  \node[inner sep=0pt, font=\sffamily\fontsize{5.4}{6.0}\selectfont, text=fInk] at (8.10, -1.80)
    {\swatch{puMeas}~\tr{Measure layout and sizes}{测量目录结构与体积}\qquad
     \swatch{puSuite}~\tr{Run full check suite}{运行完整检查套件}\qquad
     \swatch{puPlan}~\tr{Plan fix list}{制定修复清单}\qquad
     \swatch{puDel}~\tr{Delete obsolete files}{删除过时文件}\qquad
     \swatch{puFix}~\tr{Fix audit code issues}{修复审计发现的代码问题}};

  \node[hdr] at (0.02, -2.22)
    {\tr{(b) Grouped by Purpose, the Same Actions Form a Goal Tree}{(b) 按目的归组后，同一批动作构成一棵目标树}};

  \draw[tmd0] (0.10, -2.42) rectangle (16.10, -5.38);
  \fill[tmtopstripe, rounded corners=1pt] (0.14, -2.49) rectangle (16.06, -2.44);
  \node[ttl, font=\sffamily\bfseries\fontsize{6.2}{6.8}\selectfont] at (0.24, -2.54)
    {\tmv\;\tr{Prepare the repo for open-source release}{为开源发布准备仓库}};
  \node[res, font=\sffamily\fontsize{5.3}{6.0}\selectfont] at (0.47, -2.82)
    {\tr{Cleaned up and pushed to a new remote}{清理完毕并推送到新的远程仓库}};

  \draw[tmd1] (0.25, -3.08) rectangle (6.40, -5.26);
  \node[ttl, font=\sffamily\bfseries\fontsize{5.8}{6.4}\selectfont] at (0.37, -3.17) {\tmv\;\tr{Audit repo for release}{审计仓库能否发布}};
  \node[res] at (0.59, -3.43) {\tr{Code healthy; repo not publishable}{代码健康；仓库尚不可发布}};

  \draw[tmdn] (0.37, -3.70) rectangle (3.32, -5.16);
  \node[ttl] at (0.47, -3.78) {\tr{Measure layout and sizes}{测量目录结构与体积}};
  \node[res, text width=2.75cm] at (0.47, -4.02) {\tr{146 of 152 MB are run outputs}{152 MB 中有 146 MB 是运行产物}};
  \fgchips{0.72}{-4.62}{5}{0.52}{0.32}{ch=puMeas}{1,2,4,7,15,30}

  \draw[tmdn] (3.44, -3.70) rectangle (6.28, -5.16);
  \node[ttl] at (3.54, -3.78) {\tr{Run full check suite}{运行完整检查套件}};
  \node[res, text width=2.64cm] at (3.54, -4.02) {\tr{291 of 292 pass; watch test real bug}{292 项中通过 291 项；watch 测试暴露真实缺陷}};
  \fgchips{3.79}{-4.62}{5}{0.52}{0.32}{ch=puSuite}{3,5,6,10,19,23,27,29}
  \node[cav, anchor=east] at (6.18, -4.94) {$\triangle$\,\tr{2 caveats}{2 条注意}};

  \draw[tmd1] (6.55, -3.08) rectangle (15.95, -5.26);
  \node[ttl, font=\sffamily\bfseries\fontsize{5.8}{6.4}\selectfont] at (6.67, -3.17) {\tmv\;\tr{Apply release cleanup}{执行发布清理}};
  \node[res] at (6.89, -3.43) {\tr{Cleaned up and pushed}{清理完毕并已推送}};

  \draw[tmdn] (6.67, -3.70) rectangle (9.68, -5.16);
  \node[ttl] at (6.77, -3.78) {\tr{Plan fix list}{制定修复清单}};
  \node[res, text width=2.80cm] at (6.77, -4.02) {\tr{Eight tasks; synthetic fixtures}{八项任务；使用合成测试夹具}};
  \fgchips{7.02}{-4.62}{5}{0.52}{0.32}{ch=puPlan}{8,9,11,12}

  \draw[tmdn] (9.80, -3.70) rectangle (12.76, -5.16);
  \node[ttl] at (9.90, -3.78) {\tr{Delete obsolete files}{删除过时文件}};
  \node[res, text width=2.76cm] at (9.90, -4.02) {\tr{Files gone; all 74 tests pass}{文件已删除；74 项测试全部通过}};
  \fgchips{10.15}{-4.62}{5}{0.52}{0.32}{ch=puDel}{13,14,16,17,20,24,26}
  \node[cav, anchor=east] at (12.66, -4.94) {$\triangle$\,\tr{1 caveat}{1 条注意}};

  \draw[tmdn] (12.88, -3.70) rectangle (15.83, -5.16);
  \node[ttl] at (12.98, -3.78) {\tr{Fix audit code issues}{修复审计发现的代码问题}};
  \node[res, text width=2.75cm] at (12.98, -4.02) {\tr{All six audit issues fixed}{六个审计问题全部修复}};
  \fgchips{13.23}{-4.62}{5}{0.52}{0.32}{ch=puFix}{18,21,22,25,28}

\end{tikzpicture}}
  \caption{Long-range interleaving of goals in an agent trace, shown on a 30-action session that prepares a repository for open-source release. (a)~Actions are colored by the goal they serve, and each line spans a goal from its first to its last action: the actions of five goals interleave, and two goals, measuring the repository and running the check suite, stretch across nearly the entire session. (b)~Grouping the same actions by purpose recovers a goal tree in which each goal has a self-contained title and result; $\triangle$ marks caveats that qualify a result.}
  \label{fig:line-to-tree}
\end{figure}

Rewriting every entry in plain sentences still leaves a trace of several hundred actions hard to understand.
Research on discourse comprehension and working memory shows that people understand complex activity by building a hierarchical structure that separates higher-level goals from the smaller units of work that serve them, rather than by holding a flat sequence of clear sentences in mind~\citep{kintsch1978toward,sweller1988cognitive}.
A trace lacks this structure in three ways:

\begin{itemize}
  \item Routine operations dilute the main line of the task. User messages, reasoning notes, commands, file reads, tool outputs, and error messages appear in a single stream with equal visual weight. Routine probes of the environment, quota checks, and transient retries sit directly beside key design decisions and verification results, so the attention of the reader is spread over actions that matter little.
  \item There is no unit between a single action and the whole run. A trace shows the work of the agent only at two extremes: individual actions, which show what was executed but not which part of the task it served, and the final result, which omits abandoned approaches, retries, and unverified assumptions. To review a run, a person needs an intermediate unit whose result can be checked, yet a trace marks no boundary between a single action and the entire run.
  \item The actions of one line of work are spread over time. Without explicit boundaries, readers fall back on adjacency and assume that consecutive entries serve the same purpose. Long runs break this assumption whenever a rate limit, a sandbox block, or a missing dependency forces the agent to set an effort aside, turn to unrelated preparation, and return dozens of actions later. Reading the trace in order therefore mixes unrelated work and splits one coherent effort into scattered fragments. Even a short run shows the effect: in the 30-action session of \cref{fig:line-to-tree}(a), the eight actions that run the check suite are spread from \act{3} to \act{29}, interleaved with four other lines of work.
\end{itemize}

\subsection{Limitations of Existing Trace Displays}
\label{sec:existing-displays}

\begin{figure}[!htb]
  \centering
  \resizebox{\textwidth}{!}{\input{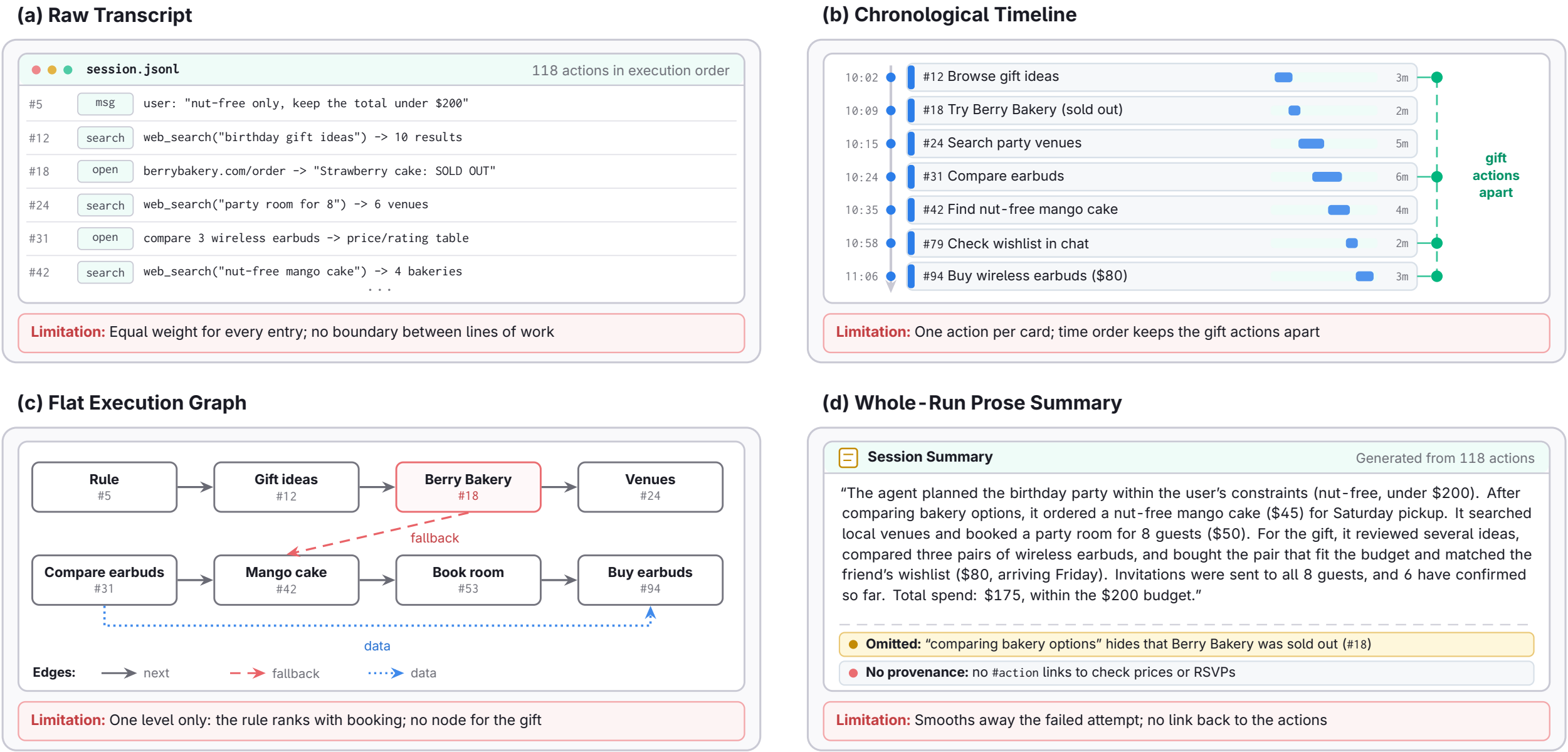}}
  \caption{Four existing formats for displaying agent traces, illustrated on the birthday-party run of \cref{fig:three-readings}. (a)~Raw transcript: every entry carries equal weight, with no boundary between lines of work. (b)~Chronological timeline: each card holds one action, and time order keeps related actions apart. (c)~Flat execution graph: links non-adjacent actions but has only one level. (d)~Whole-run prose summary: compact, but omits the failed attempt and cannot be traced to actions. None of the four groups actions by the goal they serve.}
  \label{fig:views}
\end{figure}

Existing tools display traces in four common formats.
Each improves on the raw trace in some respect, but none removes the barriers described above.
\Cref{fig:views} shows each format on the birthday-party run of \cref{fig:three-readings}.

\begin{itemize}
  \item A raw transcript, the default in command-line harnesses and chat interfaces, appends messages, commands, and tool outputs in the order they occurred (\cref{fig:views}(a)). It exhibits every barrier described above.
  \item A chronological timeline, offered by observability platforms such as LangSmith~\citep{langsmith} and Langfuse~\citep{langfuse}, wraps each action in a card with a timestamp and a duration bar, and lets the reader collapse cards (\cref{fig:views}(b)). Single actions become easier to scan, but each card still holds one action, and the time order keeps related actions apart: the four actions that serve the gift (\act{12}, \act{31}, \act{79}, \act{94}) remain separated by cards for the cake and the venue.
  \item A flat execution graph, produced by call-chain and state-tracing tools, links actions that are not adjacent, for example the failed attempt at Berry Bakery (\act{18}) to the search for another cake (\act{42}) (\cref{fig:views}(c)). The graph, however, has a single level: the rule ``nut-free and under \$200'' (\act{5}), which governs the whole run, appears as an ordinary node at the same rank as booking the room (\act{53}), and no node stands for buying the gift as a whole.
  \item A prose summary of the whole run, generated by an LLM, gives a fluent overview that reports the cost of each purchase and the number of confirmed guests (\cref{fig:views}(d)). It has the problems of agent prose described above: its sentence ``After comparing bakery options, it ordered a nut-free mango cake'' smooths away the fact that Berry Bakery was sold out, and none of its statements can be traced to the actions behind it.
\end{itemize}

The four formats thus differ in how they lay out a run, but they keep the two levels that the raw trace already has: the first three present the run one action at a time, and the prose summary condenses it as a whole.
None of them groups actions by the purpose they served.
In the birthday-party run, none of the four formats shows that \act{12}, \act{31}, \act{79}, and \act{94} together amount to buying the gift: the first three leave the reader to piece this together, and the summary does not show these actions at all.
Detail and overview therefore trade off against each other: the formats that stay close to the actions keep every action available for checking but leave the overview to the reader, while the summary provides an overview whose content depends entirely on what the model chooses to include.
Readers cannot detect what it omits, and examining any part in more depth requires querying the model again, whose response often does not present the details at the granularity the reader wants.

\section[The Goal Tree Representation]{The Goal Tree: An Intermediate Representation for Process Comprehension}
\label{sec:representation}

Understanding an agent run typically involves three aspects: which stages the agent went through, how each stage was carried out, and what each stage produced.
We capture these aspects in a \textbf{goal tree}.
Each node of the tree is a \emph{goal}, that is, a stage of the run that a user would recognize as one meaningful unit of work.
If several goals are carried out in order to achieve a larger goal, they become its children, however far apart their actions lie in the trace (\cref{fig:line-to-tree}(b)); moving down the tree thus shows how a goal was accomplished.
At the top of each tree is a task assigned to the agent, so a run with several tasks yields several trees side by side.
For each goal, the tree records whether it was achieved, what result it produced, and other information relevant to it.
\Cref{sec:levels} explains why we describe an agent run with a goal tree.
The remaining subsections define the tree: \cref{sec:goal-def} identifies the goals in a trace, \cref{sec:relations} describes how they connect, and \cref{sec:node-text} specifies what the tree records for each goal.

\subsection{Why a Goal Tree: How People Understand Purposeful Activity}
\label{sec:levels}

We describe an agent run with a goal tree because goals are the units in which people naturally understand purposeful activity.
In event-perception experiments, participants watch videos of everyday activities and press a key whenever they judge that one event has ended and another has begun; they are not told what counts as an event.
Participants agree closely on where these boundaries lie, and the boundaries tend to fall where the actor completes one goal and turns to the next~\citep{zacks2001event,zacks2007event}.
People thus tend to divide activity by goals on their own.
An agent trace offers no such division.
It records each \emph{action} that the agent executed, such as a command, a click, or a tool call, but marks no goals, so a user has to work out where each goal begins and ends, which becomes hard once a run spans hundreds of actions.
The goal tree marks these goals explicitly, so that a user sees the run in the units that they would naturally use.

Goals are also organized in levels.
In some of these experiments, participants segment the same video twice, once into the largest events they find meaningful and once into the smallest.
Each coarse boundary then lies close to a fine boundary, and each coarse event encloses a set of fine ones, so people perceive an activity as a hierarchy in which larger events are made up of smaller ones~\citep{zacks2001perceiving,zacks2007event}.
Hierarchical task analysis~\citep{annett1967task,stanton2006hta} and the abstraction hierarchy~\citep{rasmussen1985hierarchy} make the relation between levels precise: moving up one level answers \emph{why} a goal was pursued, and moving down one level answers \emph{how} it was accomplished.
The goal tree uses this relation to link each goal to its parent: the parent of a goal is the reason it was pursued, and its children are the means by which it was accomplished.

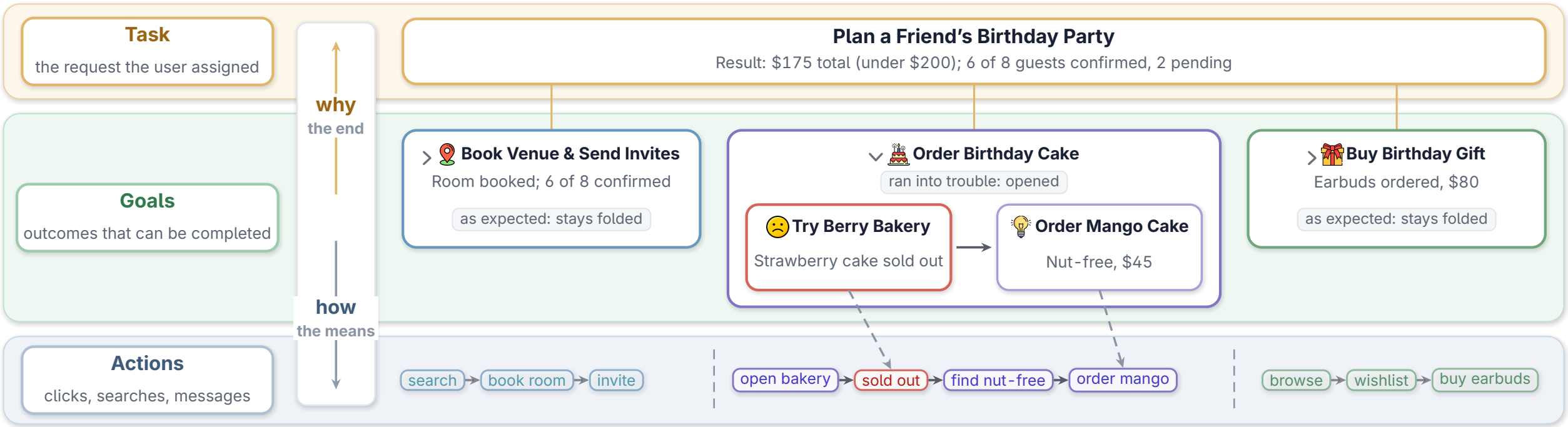
\begin{figure}[!htb]
  \centering
  \resizebox{\textwidth}{!}{
\begin{tikzpicture}[fig, x=1cm, y=1cm,
    lvl/.style={fcard, minimum width=2.70cm, minimum height=0.72cm, align=center, inner sep=2pt},
    op/.style={fchip=#1, font=\sffamily\fontsize{5.0}{5.4}\selectfont}, op/.default=n,
    tag/.style={draw=fHair, fill=fPanel, rounded corners=2pt, inner xsep=2.4pt, inner ysep=1.2pt,
                font=\sffamily\fontsize{4.9}{5.4}\selectfont, text=fMuted},
    csub/.style={fsub, font=\sffamily\bfseries\fontsize{5.5}{6.4}\selectfont}]

  \definecolor{lvTaskC}{HTML}{E2B66A}\definecolor{lvTaskF}{HTML}{FDF6EA}\definecolor{lvTaskT}{HTML}{9A6412}
  \definecolor{lvGoalC}{HTML}{9CCBAE}\definecolor{lvGoalF}{HTML}{EEF7F1}\definecolor{lvGoalT}{HTML}{2F7A4C}
  \definecolor{lvActC}{HTML}{AFC0D4}\definecolor{lvActF}{HTML}{EFF3F8}\definecolor{lvActT}{HTML}{3E5A7A}
  \fill[fpanel, fill=lvTaskF, draw=lvTaskC!60] (0, 0) rectangle (16.80, -1.02);
  \fill[fpanel, fill=lvGoalF, draw=lvGoalC!60] (0, -1.18) rectangle (16.80, -3.42);
  \fill[fpanel, fill=lvActF, draw=lvActC!60] (0, -3.58) rectangle (16.80, -4.52);

  \node[lvl, draw=lvTaskC, line width=0.8pt] at (1.55, -0.51) {{\fTitle\color{lvTaskT}\tr{Task}{任务}}\\[1pt]{\fText\tr{the request the user assigned}{用户布置的请求}}};
  \node[lvl, draw=lvGoalC, line width=0.8pt] at (1.55, -2.30) {{\fTitle\color{lvGoalT}\tr{Goals}{目标}}\\[1pt]{\fText\tr{outcomes that can be completed}{可以完成的结果}}};
  \node[lvl, draw=lvActC, line width=0.8pt] at (1.55, -4.05) {{\fTitle\color{lvActT}\tr{Actions}{动作}}\\[1pt]{\fText\tr{clicks, searches, messages}{点击、搜索、发消息}}};

  \draw[fill=white, draw=fHair, rounded corners=3pt, line width=0.5pt, fshadow] (3.16, -0.20) rectangle (4.00, -4.32);
  \draw[farrow, draw=lvTaskC] (3.58, -2.05) -- (3.58, -0.40);
  \node[ftitle, text=lvTaskT, fill=white, align=center, inner sep=1pt] at (3.58, -1.20) {\tr{why}{为什么}\\[-1pt]{\fNote\tr{the end}{目的}}};
  \draw[farrow, draw=lvActC!80!black] (3.58, -2.55) -- (3.58, -4.15);
  \node[ftitle, text=lvActT, fill=white, align=center, inner sep=1pt] at (3.58, -3.38) {\tr{how}{怎么做}\\[-1pt]{\fNote\tr{the means}{手段}}};

  \draw[fgoal, draw=lvTaskC, line width=0.8pt] (4.30, -0.16) rectangle (16.60, -0.86);
  \node[ftitle] at (10.45, -0.36) {\tr{Plan a Friend's Birthday Party}{为朋友筹办生日派对}};
  \node[ftext] at (10.45, -0.64) {\tr{Result: \$175 total (under \$200); 6 of 8 guests confirmed, 2 pending}{结果：共 \$175（低于 \$200）；8 位客人中 6 位确认，2 位未回复}};

  \foreach \gx in {5.90, 10.45, 15.00} {\draw[lvTaskC, line width=0.6pt] (\gx, -0.86) -- (\gx, -1.36);}

  \draw[fgoal, draw=venueC, fill=white, line width=0.8pt] (4.30, -1.36) rectangle (7.50, -2.62);
  \node[csub] at (5.90, -1.62) {\tmgt\;\ficon[0.24cm]{venue}\,\tr{Book Venue \& Send Invites}{订场地并发邀请}};
  \node[ftext] at (5.90, -1.92) {\tr{Room booked; 6 of 8 confirmed}{已订场地；6/8 人确认}};
  \node[tag] at (5.90, -2.32) {\tr{as expected: stays folded}{进展顺利：保持折叠}};

  \draw[fgoal, draw=cakeC, fill=white, line width=0.8pt] (7.80, -1.36) rectangle (13.10, -3.26);
  \node[csub] at (10.45, -1.62) {\tmv\;\ficon[0.24cm]{cake}\,\tr{Order Birthday Cake}{订生日蛋糕}};
  \node[tag] at (10.45, -1.92) {\tr{ran into trouble: opened}{遇到问题：展开}};
  \draw[fbad] (8.00, -2.16) rectangle (10.20, -3.08);
  \node[csub] at (9.10, -2.40) {\ficon[0.24cm]{sad}\,\tr{Try Berry Bakery}{试订 Berry Bakery}};
  \node[ftext] at (9.10, -2.78) {\tr{Strawberry cake sold out}{草莓蛋糕已卖光}};
  \draw[farrow] (10.26, -2.62) -- (10.64, -2.62);
  \draw[fcard, draw=cakeC!70] (10.70, -2.16) rectangle (12.90, -3.08);
  \node[csub] at (11.80, -2.40) {\ficon[0.24cm]{idea}\,\tr{Order Mango Cake}{改订芒果蛋糕}};
  \node[ftext] at (11.80, -2.78) {\tr{Nut-free, \$45}{无坚果，\$45}};

  \draw[fgoal, draw=giftC, fill=white, line width=0.8pt] (13.40, -1.36) rectangle (16.60, -2.62);
  \node[csub] at (15.00, -1.62) {\tmgt\;\ficon[0.24cm]{gift}\,\tr{Buy Birthday Gift}{买生日礼物}};
  \node[ftext] at (15.00, -1.92) {\tr{Earbuds ordered, \$80}{已订耳机，\$80}};
  \node[tag] at (15.00, -2.32) {\tr{as expected: stays folded}{进展顺利：保持折叠}};

  \begin{scope}[opacity=0.7, start chain=va going right, node distance=0.16cm]
    \node[op=venue, on chain] (a1) at (4.62, -4.05) {\tr{search}{搜索}};
    \node[op=venue, on chain] (a2) {\tr{book room}{订房间}};
    \node[op=venue, on chain] (a3) {\tr{invite}{发邀请}};
    \draw[farrow] (a1) -- (a2); \draw[farrow] (a2) -- (a3);
  \end{scope}
  \draw[fFaint, densely dashed, line width=0.5pt] (7.65, -3.72) -- (7.65, -4.38);

  \begin{scope}[start chain=vb going right, node distance=0.16cm]
    \node[op=cake, on chain] (b1) at (8.42, -4.05) {\tr{open bakery}{打开蛋糕店}};
    \node[op=bad, on chain] (b2) {\tr{sold out}{已卖光}};
    \node[op=cake, on chain] (b3) {\tr{find nut-free}{找无坚果款}};
    \node[op=cake, on chain] (b4) {\tr{order mango}{订芒果蛋糕}};
  \end{scope}
  \draw[farrow] (b1) -- (b2); \draw[farrow] (b2) -- (b3); \draw[farrow] (b3) -- (b4);
  \draw[fdash] (9.10, -3.08) -- (b2.north);
  \draw[fdash] (11.80, -3.08) -- (b4.north);

  \draw[fFaint, densely dashed, line width=0.5pt] (13.25, -3.72) -- (13.25, -4.38);
  \begin{scope}[opacity=0.7, start chain=vc going right, node distance=0.16cm]
    \node[op=gift, on chain] (c1) at (13.92, -4.05) {\tr{browse}{看礼物}};
    \node[op=gift, on chain] (c2) {\tr{wishlist}{查心愿单}};
    \node[op=gift, on chain] (c3) {\tr{buy earbuds}{买耳机}};
    \draw[farrow] (c1) -- (c2); \draw[farrow] (c2) -- (c3);
  \end{scope}

\end{tikzpicture}}
  \caption{Three-level structure of an agent run, illustrated on the birthday-party run. The task is the request assigned by the user, goals are completable outcomes pursued to fulfill it, and actions are the individual operations recorded in the trace. Moving up a level explains why a goal was pursued, and moving down shows how it was accomplished. Goals that proceed as expected, such as buying the gift, can stay folded; only the goal that runs into trouble, ordering the cake, needs to be opened.}
  \label{fig:theory}
\end{figure}

Activity theory~\citep{leontev1978activity,kaptelinin2006acting} adds the levels above and below these goals (\cref{fig:theory}).
Above them is the overall activity, driven by a motive.
Below them are operations, which carry out a goal and adapt to the conditions at hand but have no goal of their own.
An agent run has the same three levels.\footnote{Activity theory names its three levels activity, action, and operation, so its \emph{action} is the goal level. We follow agent research instead, where an action is a single command, click, or tool call that the agent executes~\citep{yao2023react}. In our terms, the three levels are the task, the goals, and the actions.}
The task that the user assigned is the overall activity and sits at the top of the goal tree, the goals nest beneath it, and the actions recorded in the trace are the operations, each attached to the goal it served.

People also adjust the level at which they follow an activity.
The same experiments show that when an activity unfolds as expected, people segment it coarsely, and when something surprising happens, they switch to a finer grain~\citep{zacks2007event}.
People describe their own actions in the same way: at the highest level that still serves, and at a lower level once the action runs into difficulty~\citep{vallacher1987action}.
A goal tree lets a user do the same: they can stop at a goal that went as expected and descend only into goals that ran into trouble.
This works only if each goal can be understood at its own level without its children, so every node records what its goal achieved (\cref{sec:node-text}).

\subsection{Identifying Goals in a Trace}
\label{sec:goal-def}

The previous section grounded the goal tree in how people perceive purposeful activity.
An agent trace, however, contains more than purposeful activity.
Alongside the work the agent pursues, it records rules the user sets, plans the agent never carries out, actions such as scrolling a page or waiting for a reply, and incidents such as a dropped connection.
\emph{None of these is a goal}, yet a user may need any of them.
The goal tree therefore has to determine which parts of a trace are goals and give the rest a place in the tree.

A part of a trace counts as a goal only if it meets three criteria: (1)~the agent worked toward it, (2)~it could be completed, and (3)~it produced a result of its own.
Unexecuted plans and incidents fail criterion~(1): the agent never worked toward a plan it did not execute, and it did not pursue a dropped connection, which simply happened to it.
Rules fail criterion~(2): a rule holds for as long as the work it governs lasts, so it can never be completed.
Actions such as scrolling a page or waiting for a reply fail criterion~(3): they produce no result apart from the goal they serve.

\subsection{How Goals Connect}
\label{sec:relations}

Identifying the goals in a trace does not yet produce a tree, because the trace does not record how the goals relate to one another.
The goal tree describes these relations in three parts: (1)~each goal is linked to its parent, the larger goal it was carried out to achieve; (2)~the children of the same goal are related to one another; and (3)~a goal without a parent stands at the top of a tree of its own.

The relation between a goal and its children reflects how work is broken down.
An agent rarely accomplishes a large goal directly through actions; it divides the goal into several smaller goals, which become its children.
Each smaller goal may be divided again in the same way, until a goal can be accomplished directly through actions.
We regard such a goal as consisting of these actions, and in the goal tree we attach the actions to it.
A goal that has been divided has several children, and these children are not all related to one another in the same way.

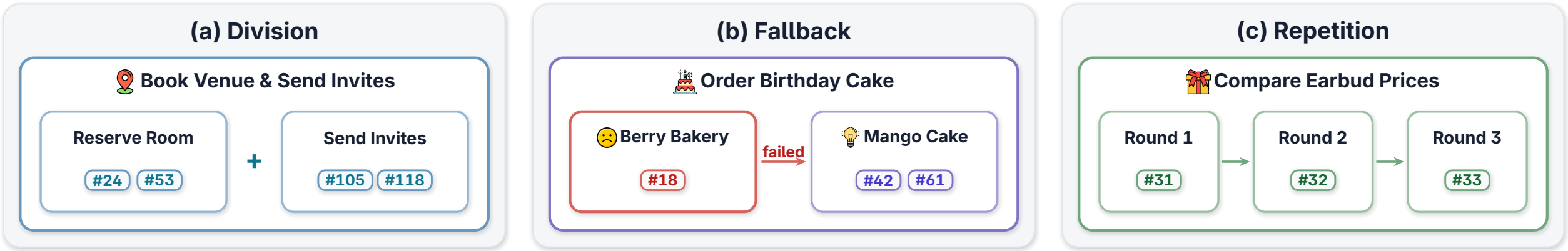
\begin{figure}[!htb]
  \centering
  \resizebox{\textwidth}{!}{
\begin{tikzpicture}[fig, x=1cm, y=1cm,
    csub/.style={fsub, font=\sffamily\bfseries\fontsize{5.6}{6.4}\selectfont},
    rel/.style={font=\sffamily\bfseries\fontsize{5.0}{5.6}\selectfont, inner sep=1pt}]

  \foreach \i/\head in {0/{\tr{(a) Division}{(a) 分工}}, 1/{\tr{(b) Fallback}{(b) 替代}}, 2/{\tr{(c) Repetition}{(c) 重复}}} {
    \pgfmathsetmacro{\xo}{\i*5.70}
    \fill[fpanel] (\xo, 0) rectangle (\xo+5.40, -2.62);
    \node[fhead] at (\xo+2.70, -0.30) {\head};
  }

  \draw[fgoal, draw=venueC, line width=0.8pt] (0.18, -0.58) rectangle (5.22, -2.44);
  \node[ftitle] at (2.70, -0.84) {\ficon[0.26cm]{venue}\,\tr{Book Venue \& Send Invites}{订场地并发出邀请}};
  \draw[fcard, draw=venueC!70] (0.40, -1.16) rectangle (2.40, -2.24);
  \node[csub] at (1.40, -1.44) {\tr{Reserve Room}{预订场地}};
  \node[fchip=venue] at (1.12, -1.90) {\#24};
  \node[fchip=venue] at (1.68, -1.90) {\#53};
  \draw[fcard, draw=venueC!70] (3.00, -1.16) rectangle (5.00, -2.24);
  \node[csub] at (4.00, -1.44) {\tr{Send Invites}{发出邀请}};
  \node[fchip=venue] at (3.68, -1.90) {\#105};
  \node[fchip=venue] at (4.32, -1.90) {\#118};
  \node[rel, text=venueT, font=\sffamily\bfseries\fontsize{9}{9}\selectfont] at (2.70, -1.70) {+};

  \begin{scope}[xshift=5.70cm]
    \draw[fgoal, draw=cakeC, line width=0.8pt] (0.18, -0.58) rectangle (5.22, -2.44);
    \node[ftitle] at (2.70, -0.84) {\ficon[0.26cm]{cake}\,\tr{Order Birthday Cake}{订生日蛋糕}};
    \draw[fbad] (0.40, -1.16) rectangle (2.40, -2.24);
    \node[csub] at (1.40, -1.44) {\ficon[0.22cm]{sad}\,\tr{Berry Bakery}{Berry Bakery}};
    \node[fchip=bad] at (1.40, -1.90) {\#18};
    \draw[fcard, draw=cakeC!70] (3.00, -1.16) rectangle (5.00, -2.24);
    \node[csub] at (4.00, -1.44) {\ficon[0.22cm]{idea}\,\tr{Mango Cake}{芒果蛋糕}};
    \node[fchip=cake] at (3.72, -1.90) {\#42};
    \node[fchip=cake] at (4.28, -1.90) {\#61};
    \draw[farrow, draw=badC] (2.46, -1.70) -- (2.94, -1.70);
    \node[rel, text=badT, above] at (2.70, -1.70) {\tr{failed}{失败}};
  \end{scope}

  \begin{scope}[xshift=11.40cm]
    \draw[fgoal, draw=giftC, line width=0.8pt] (0.18, -0.58) rectangle (5.22, -2.44);
    \node[ftitle] at (2.70, -0.84) {\ficon[0.26cm]{gift}\,\tr{Compare Earbud Prices}{比较耳机价格}};
    \foreach \k/\id in {0/31, 1/32, 2/33} {
      \pgfmathsetmacro{\xl}{0.40+\k*1.66}
      \draw[fcard, draw=giftC!70] (\xl, -1.16) rectangle (\xl+1.28, -2.24);
      \pgfmathtruncatemacro{\rn}{\k+1}
      \node[csub] at (\xl+0.64, -1.44) {\tr{Round \rn}{第 \rn 轮}};
      \node[fchip=gift] at (\xl+0.64, -1.90) {\#\id};
    }
    \foreach \k in {0, 1} {
      \pgfmathsetmacro{\xa}{0.40+\k*1.66+1.32}
      \draw[farrow, draw=giftC] (\xa, -1.70) -- (\xa+0.30, -1.70);
    }
  \end{scope}

\end{tikzpicture}}
  \caption{Taxonomy of relations among the child goals of a parent goal, drawn from the birthday-party run: (a)~division, (b)~fallback, and (c)~repetition.}
  \label{fig:siblings}
\end{figure}

The relation among the children of a goal depends on how they were carried out.
Hierarchical task analysis lists several ways in which the subgoals of a goal may be carried out: in a fixed order, in any order, concurrently, by selecting one according to a condition, or repeatedly in a cycle~\citep{stanton2006hta}.
A trace records a single execution, in which these ways are not all distinguishable.
Whether the subgoals follow a fixed order or any order, or are carried out concurrently, each of them accomplishes a different part of the goal, so in a trace they relate in the same way: they divide the work of the goal among them.
A cycle remains visible in a trace as the same work carried out repeatedly.
A selection leaves no mark when the agent chooses correctly, since only the chosen child appears and it looks like any other child that accomplishes part of the goal.
When the choice fails, however, the agent falls back on another option, and the trace shows the failed child followed by the child that replaced it.
In a trace, the children of a goal are therefore related to one another in one of three ways, which we call division, repetition, and fallback (\cref{fig:siblings}).

Following parent links upward from any goal ends at a goal that was not carried out to achieve any larger goal.
In activity theory, this end of the chain is the activity itself, which is driven by a motive arising from a need rather than by a further goal~\citep{leontev1978activity}.
An agent has no needs of its own, so the motive of its activity always comes from outside: from a person, or from another agent, as when a parent agent delegates part of its work to a subagent.
Such a goal is therefore an external request, and each request becomes a task at the top of a goal tree.
The first message of a run sets the initial motive and becomes the first task.
Because a run is interactive, further messages may arrive from outside, and each of them either changes the motive or guides the work in progress.
A message that changes the motive asks the agent for something new and therefore becomes a new task, which heads a new goal tree alongside the existing ones.
A message that guides the work in progress asks for nothing new and therefore belongs to the task already under way.

\subsection{Information Recorded for Each Goal}
\label{sec:node-text}

The goals and their relations fix the frame in which the tree presents a run, but what a user learns from the tree depends on the information recorded for each goal.
This information should let a user grasp quickly what the agent did at each stage and what it concluded.
It must therefore be dense, conveying much in few words, and easy to understand.
The tree meets these two requirements through what it records for each goal and how it presents that information.

The information that a user seeks about a goal varies with the goal.
It may concern how the goal was carried out, for instance whether the agent interacted with a person or delegated work to a subagent; what the goal produced, for instance the files the agent created and their principal content; or, for a goal that failed, the cause of the failure.
For each goal, the tree records a summary of the information that a user is likely to seek about that goal.
By contrast, much of what the trace records about the agent's individual operations, such as the number of pages it scrolled or the time it spent awaiting a reply, is in most cases of little relevance to a user.
Such information is excluded from the summary and remains in the actions, where it is still available for inspection.

To make the summary easy to understand, the tree presents its information at two levels of detail.
The most important information about each goal appears on the node itself, where a user can see it directly without opening anything.
More extensive information is placed in a detail card attached to the node and becomes visible only when the user chooses to learn more about the goal.
A user surveying the tree therefore reads the nodes, and reads a detail card only for a goal that warrants closer attention (\cref{sec:levels}).
At its core, a node records three items: a title stating what the goal set out to achieve, a status indicating whether it was achieved, failed, or was abandoned, and a one-line result stating its principal outcome.
The detail card records the information that does not fit on the node, such as how the work proceeded, the rules that governed it, the plans left unexecuted, and the incidents that occurred.
Each statement in the card is linked to the actions on which it rests, so that a user can check it against the trace.

\section[Retrospective Goal-Tree Reconstruction]{Reconstructing Goal Trees Retrospectively from Linear Traces}
\label{sec:reconstruction}

Having defined the target goal tree in \cref{sec:representation}, we now describe how \sys{} builds it from a flat log of actions that have already happened.
To this end, we first state the problem and the challenges it raises (\cref{sec:recon-problem}), then present the overall design (\cref{sec:workflow}), and finally describe each of its components (\cref{sec:prep,sec:step-edit,sec:consolidation,sec:goal-info}).

\subsection{Problem and Challenges}
\label{sec:recon-problem}
\label{sec:prospective-vs-retro}

\begin{figure}[!htb]
  \centering
  \resizebox{0.72\textwidth}{!}{
\begin{tikzpicture}[fig,
    g/.style={fcard, draw=#1, fill=#1!12, line width=0.75pt, font=\sffamily\bfseries\fontsize{5.0}{5.6}\selectfont, text=fInk, minimum width=1.0cm, minimum height=0.36cm, inner sep=1.5pt},
    g/.default=goalC,
    rootg/.style={g=ruleC, minimum width=1.2cm},
    hd/.style={font=\sffamily\bfseries\fontsize{6.2}{7.0}\selectfont, text=fInk},
    ds/.style={font=\sffamily\fontsize{4.7}{5.6}\selectfont, text=fMuted, align=center},
    dot/.style={circle, minimum size=0.17cm, inner sep=0pt, line width=0.55pt, draw=#1, fill=#1!22},
    dot/.default=nC,
    flow/.style={-{Stealth[length=2.6pt,width=2.3pt]}, draw=fArrow, line width=0.55pt}]
  \fill[fpanel] (-1.09, 0.86) rectangle (3.71, -2.62);
  \fill[fpanel] (4.01, 0.86) rectangle (8.81, -2.62);

  \node[hd] at (1.31,0.62) {\tr{(a) Prospective Planning}{(a) 事前规划}};
  \node[ds] at (1.31,0.34) {\tr{decompose, then act}{先分解，再执行}};
  \node[g] (r1) at (1.45,-0.28) {\tr{goal}{目标}};
  \node[g] (s1) at (0.7,-1.05) {\tr{sub 1}{子目标 1}};
  \node[g] (s2) at (2.2,-1.05) {\tr{sub 2}{子目标 2}};
  \foreach \i/\x in {1/0.25,2/0.7,3/1.15,4/1.75,5/2.2,6/2.65} \node[dot=goalC] (t\i) at (\x,-1.82) {};
  \draw[flow] (r1) -- (s1); \draw[flow] (r1) -- (s2);
  \foreach \i in {1,2,3} \draw[flow] (s1) -- (t\i);
  \foreach \i in {4,5,6} \draw[flow] (s2) -- (t\i);
  \draw[->, line width=0.9pt, draw=goalC!45] (-0.12,-0.22) -- (-0.12,-1.85);
  \node[ds, rotate=90] at (-0.32,-1.05) {\tr{direction}{构建方向}};

  \begin{scope}[xshift=4.33cm]
  \node[hd] at (2.08,0.62) {\tr{(b) Retrospective Reconstruction}{(b) 事后重建}};
  \node[ds] at (2.08,0.34) {\tr{observe actions, infer \& revise}{由证据推断并随新证据修订}};
  \node[rootg] (ur) at (1.55,-0.28) {\tr{user root}{用户根目标}};
  \node[g=giftC] (u1) at (0.72,-1.05) {\tr{sub 1}{子目标 1}};
  \node[g=cakeC] (u2) at (2.32,-1.05) {\tr{sub 2}{子目标 2}};
  \foreach \i/\x/\c in {1/0.2/giftC,2/0.65/giftC,3/1.1/cakeC,4/1.55/cakeC,5/2.0/giftC,6/2.45/cakeC}
    \node[dot=\c] (b\i) at (\x,-1.82) {};
  \node[dot=fFaint, fill=white, dash pattern=on 1.1pt off 0.7pt] (b7) at (2.9,-1.82) {};
  \foreach \i in {1,2,5} \draw[-{Stealth[length=2.6pt,width=2.3pt]}, draw=giftC, line width=0.5pt] (b\i) -- (u1);
  \foreach \i in {3,4,6} \draw[-{Stealth[length=2.6pt,width=2.3pt]}, draw=cakeC, line width=0.5pt] (b\i) -- (u2);
  \draw[fdash, line width=0.55pt] (b7) -- (u2);
  \node[ds, text=fMuted, anchor=west] at (2.82,-1.44) {\tr{deferred}{条件暂挂}};
  \draw[flow, dashed, draw=fFaint] (ur) -- (u1);
  \draw[flow, dashed, draw=fFaint] (ur) -- (u2);
  \draw[flow, draw=modelC, line width=0.7pt, bend left=22] (u1.east) to node[above, font=\sffamily\bfseries\fontsize{4.8}{5.2}\selectfont, text=modelC] {\tr{revise}{修订}} (u2.west);
  \draw[->, line width=0.9pt, draw=modelC!45] (3.78,-1.85) -- (3.78,-0.22);
  \node[ds, rotate=90] at (3.98,-1.05) {\tr{evidence flow}{证据流向}};
  \end{scope}
  \node[ds, anchor=north, text width=2.8cm] at (1.45,-2.04) {\tr{actions follow a fixed plan}{动作按既定计划展开}};
  \node[ds, anchor=north, text width=3.5cm] at (6.41,-2.04) {\tr{interleaved actions; placements revise as evidence arrives}{动作交错发生；随证据到达动态修正结构}};
\end{tikzpicture}}
  \caption{Comparison of prospective planning and retrospective reconstruction. (a)~Planning decomposes a goal into subgoals before acting, so the actions follow a fixed plan. (b)~Reconstruction starts from observed actions: it anchors the root in the user request, infers which goal each interleaved action serves, and revises earlier placements as new evidence arrives.}
  \label{fig:directions}
\end{figure}
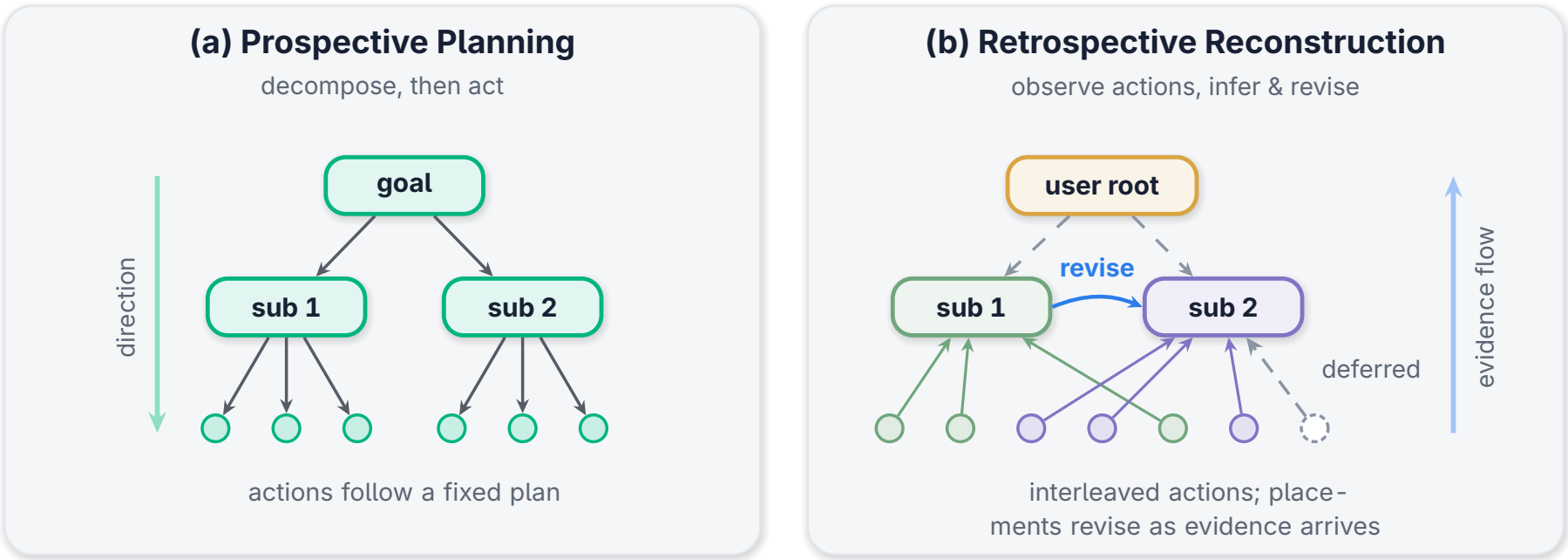

The problem is to reconstruct the goal trees of a run from its trace.
This problem runs in the opposite direction to task planning (\cref{fig:directions}).
Planning starts from a goal and decomposes it into subgoals before any action is taken, so the tree exists before the actions.
Reconstructing a goal tree from a trace starts instead from actions that have already happened, and because the trace marks no goals, the goal that each action served must be inferred from the actions themselves.

Many agents write plans into their traces, and these plans might seem to supply the tree directly.
However, such plans often depart from the work actually carried out, because a plan records what the agent intended before it ran into obstacles.
For instance, in the birthday-party run, the agent planned to order a strawberry cake from Berry Bakery, but the cake was sold out, and the agent ordered a nut-free mango cake instead.
A plan can therefore serve only as a hint for reconstructing the goal tree, and a goal tree that reflects what the agent actually did must be determined by the actions it executed.

The reconstruction of a goal tree has to be incremental: as new actions arrive, the tree reconstructed so far is updated to account for them.
In many cases, users need a fairly timely understanding of the agent's behavior.
If the tree were reconstructed only after the agent had finished running, users would miss the chance to notice problems and correct the agent while it is still running.

Incremental reconstruction faces a difficulty: information that bears on part of a trace may appear only in later actions, so the understanding of the goal hierarchy at any point is incomplete.
Several pieces of work may serve the same larger goal, yet until the agent takes the step that connects them, nothing in the trace shows that they belong together.
For instance, in the birthday-party run, the agent checked a wishlist that the friend had shared in a chat (\act{79}), which at first looked like a separate task.
It became clear that the check served the choice of the gift only later, when the agent bought the earbuds on that wishlist (\act{94}).
When the goal tree is reconstructed, it should rest on the facts available at that point, namely the actions seen so far: after each update, the tree should take the most reasonable form that these actions support, and later updates may revise it.
This is because predicting how the run might continue would require considering many possible futures, which would make the whole system far more complex.

\subsection{Design Overview}
\label{sec:workflow}

\begin{figure}[!htb]
  \centering
  \resizebox{\textwidth}{!}{\input{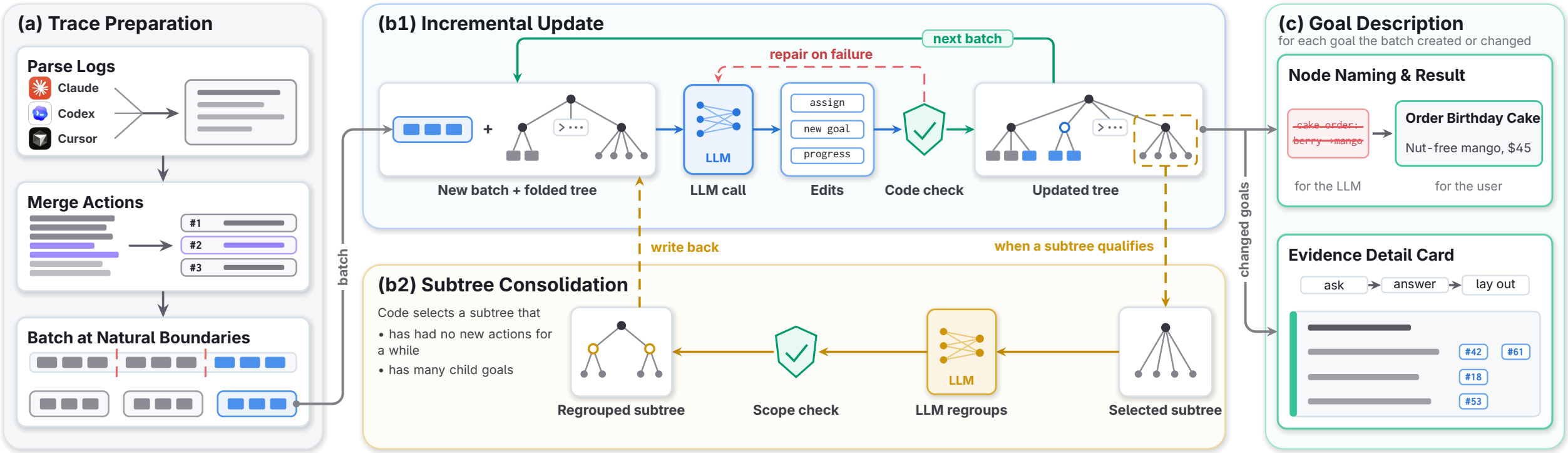}}
  \caption{Overview of the \sys{} pipeline, which turns raw agent logs into goal trees in three phases. (a)~Trace preparation parses the logs of each harness into a numbered action stream and closes batches at natural boundaries. (b)~Tree reconstruction processes one batch at a time: in (b1)~incremental update, an LLM proposes edits that code checks before applying them, and once a subtree has received no recent actions and has many child goals, (b2)~subtree consolidation regroups it. (c)~Goal description rewrites the title, result, and detail card of each goal that the batch created or changed.}
  \label{fig:pipeline}
\end{figure}

\Cref{fig:pipeline} shows an overview of \sys{}.
\sys{} reconstructs goal trees with an LLM and deterministic code, which handle different parts of the work.
Deciding how new actions fit into the tree requires reading what the actions did, so \sys{} leaves these decisions to the LLM.
They are the decisions defined in \cref{sec:representation}.
Code handles the other work, such as extracting the sequence of actions from the trace, preparing the input for the LLM, and checking that the output of the LLM is correct.
This work follows fixed procedures, so doing it in code reduces cost and ensures accuracy.

\sys{} consists of four components.
Trace preparation converts the logs of a run into a numbered stream of actions and gathers consecutive actions into batches as they arrive (\cref{sec:prep}).
Incremental update processes one batch at a time.
For each batch, the LLM proposes edits that fit the new actions into the tree, and code checks the edits before committing them (\cref{sec:step-edit}).
Subtree consolidation reorganizes subtrees whose children have piled up in a flat list, which per-batch edits rarely do on their own (\cref{sec:consolidation}).
Goal description writes the title, result, and detail card of each goal that an update created or modified (\cref{sec:goal-info}).
\Cref{alg:recon} lists the main loop that connects these components.

\begin{algorithm}[!htb]
  \caption{Incremental goal-tree reconstruction.}
  \label{alg:recon}
  \begin{algorithmic}[1]
    \Require batches $B_1,\dots,B_n$ of the action stream
    \Ensure goal trees $T$
    \State $T \gets \emptyset$;\; $\mathit{brief} \gets \emptyset$
    \For{$t = 1$ \textbf{to} $n$}
      \State $V \gets \Call{Fold}{T}$ \Comment{\cref{sec:step-edit}}
      \State $E \gets \Call{ProposeEdits}{V, \mathit{brief}, B_t}$ \Comment{one LLM call}
      \While{$\Call{Check}{T, E, B_t}$ reports violations, for a bounded number of rounds}
        \State $E \gets \Call{RepairEdits}{E, \text{violations}}$
      \EndWhile
      \State $T \gets \Call{Apply}{T, E}$; settle pending placements that have waited long enough
      \For{each subtree $S$ of $T$ with no recent actions and many child goals} \Comment{\cref{sec:consolidation}}
        \State $E_S \gets \Call{Consolidate}{S}$ \Comment{separate LLM call}
        \State apply $E_S$ if it changes only $S$, else repair or roll back
      \EndFor
      \State describe the goals created or modified in this batch \Comment{\cref{sec:goal-info}}
    \EndFor
    \State \Return $T$
  \end{algorithmic}
\end{algorithm}

\subsection{Trace Preparation}
\label{sec:prep}
\label{sec:step-normalize}

The raw trace of a run cannot be passed to the LLM as it is, for two reasons.
First, agent harnesses record runs in different formats, and WorkBuddy, Claude Code, Codex, Cursor, Pi, and Antigravity each use their own; converting them into one uniform format makes the later processing easier for the LLM.
Second, a raw trace is long, and most of its content does little to show which goal each action served.
Tool outputs and call arguments alone account for nearly 87\% of the tokens in coding trajectories~\citep{xiao2025agentdiet}, and a long run adds many repetitions of the same polling action and long passages of the agent's reasoning.
Passing all of this to the LLM would spend most of its input on content that does not help identify goals.

Trace preparation therefore converts each trace into a compact, numbered stream of actions.
A separate parser for each harness reads its log format and extracts the user messages, agent messages, tool calls, and tool results in the order in which they occurred.
These events are then turned into actions in a way that keeps what helps identify goals and condenses the rest.
Consecutive calls of the same kind are merged into one action, so that three file reads in a row become a single action, and routine polling is reduced to a few named kinds.
The agent's reasoning before each action is reduced to the sentence that states what the action is meant to do, and this sentence serves only as a hint.
Changes to files are taken from the patches and commands recorded in the log rather than from the files on disk after the run, so that versions overwritten after a failed attempt remain visible.

Finally, trace preparation gathers the actions into batches for incremental update (\cref{sec:step-edit}).
Batches are formed in the same way whether the run is still in progress or has already finished.
Feeding the LLM input in batches of the same form keeps its input standardized, which makes the behavior of the LLM easier to tune and control.
New actions are added to the current batch as they arrive, and a finished trace is fed in as if its actions were arriving one by one.
Once the batch reaches a size within a fixed range, it is closed at the next natural boundary.
A natural boundary is a point where the work is likely to change, for example just before a user message, a plan update, or an announcement by the agent that it is starting new work.
Closing a batch at such a point keeps one exchange from being split across two batches.

\subsection{Incremental Update}
\label{sec:step-edit}
\label{sec:folding}
\label{sec:neuro-symbolic}

\begin{figure}[!htb]
  \centering
  \ifzh\includegraphics[width=\textwidth]{fig_prompt_zh}\else\includegraphics[width=\textwidth]{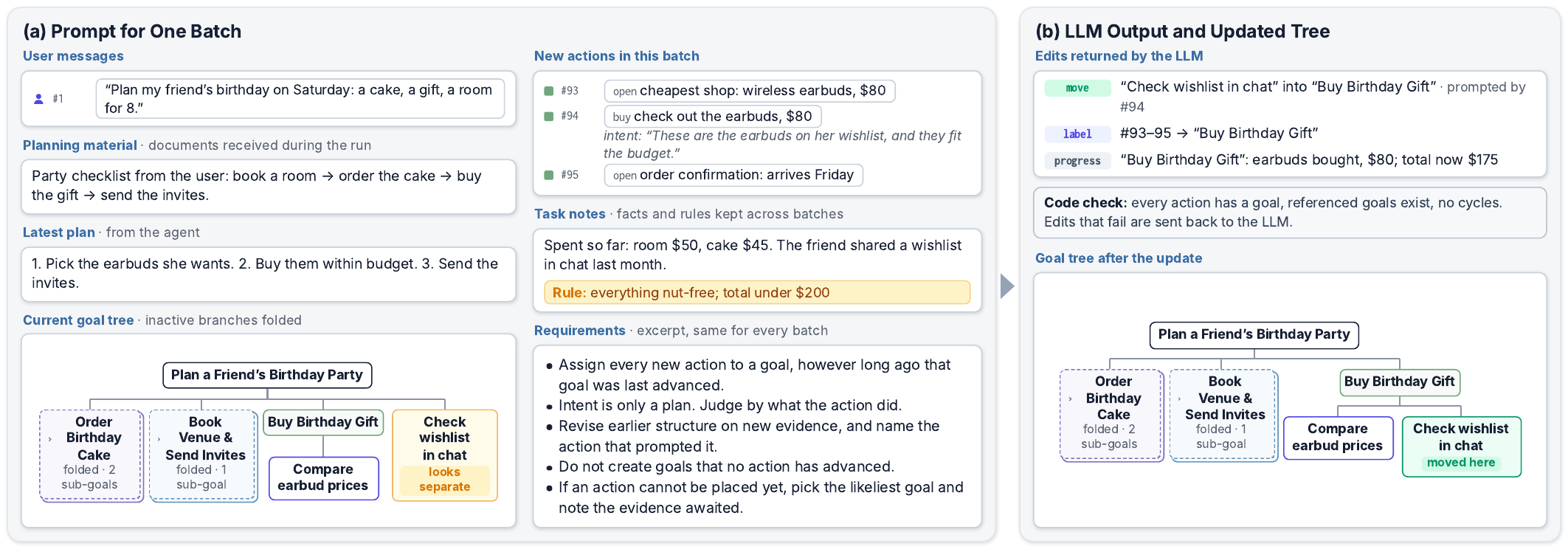}\fi
  \caption{Prompt design and output format of the LLM call in incremental update, illustrated on one batch of the birthday-party run (abridged). (a)~Prompt: context specific to the batch, including user messages, planning material, the agent's latest plan, the folded goal tree, the new actions, and task notes, combined with requirements shared by all batches. (b)~Output: the LLM returns a list of edits rather than a new tree, here moving the wishlist check under the gift goal on the evidence of \act{94}; code checks the edits and applies them to the tree.}
  \label{fig:prompt}
\end{figure}

Incremental update integrates each batch of new actions into the goal tree through a single LLM call.
For each action in the batch, the call determines which goal the action served, whether that goal already exists in the tree or must be created, and whether the action calls for revising the structure built from earlier batches.
However, the goal that an action served is rarely evident from the action alone, since opening an email or sending a chat message can serve many different goals.
The quality of these decisions therefore depends on whether the input supplies enough context.
\Cref{fig:prompt} shows the input and output of this call for one batch from the birthday-party run.

Three sources may contain information about the goals of the run.
The first is the messages of the user, which assign the task and typically establish the direction of its top-level goal.
The second is the planning material that the agent receives during the run, including task briefs, specifications, and workflow documents, which describe the stages of the work from the top down.
The third is the most recent plan written by the agent itself, which often indicates the steps it will take next.
All three describe intended work rather than completed work, so they are included in the prompt as hints.

In addition to these sources, the input describes the work completed so far and the new actions themselves.
The completed work is represented by the current goal tree, in which each goal carries a summary and a note on its progress.
Because the tree grows throughout the run, including it in full would lengthen the input with every batch.
Code therefore presents in full only the branches advanced recently and condenses the remaining branches to their titles and statuses.
A folded branch can still receive new actions, and the LLM can request that it be presented in full in the next batch.
The LLM also maintains brief task notes, which record facts and rules established early in the run that later batches still need.
Each new action is accompanied by the sentence in the agent's reasoning that states its purpose, and the input also includes several actions immediately preceding the batch, so that the LLM can see the point from which the new actions continue.

The prompt states a requirement for each of the three decisions, and all of these requirements rest on the actions seen so far.
First, the LLM must assign every new action to a goal.
The goal may lie anywhere in the tree, including within a folded branch, since the agent often sets work aside and returns to it later.
If the goal of an action cannot yet be determined, the LLM assigns the action to the most likely goal and notes the evidence it awaits, and a later batch confirms or corrects the assignment.
Second, the LLM creates a new goal only when an action in the batch has started it, so a step that appears in a plan but has not been started receives no goal.
Third, the LLM revises the structure built from earlier batches only when new actions show that it no longer fits, and it names the action that prompted each revision, so that every change to the tree can be traced to its evidence.

The LLM returns its decisions as a list of edits to the tree rather than as a new tree.
Each edit names the goals or actions it changes, for instance by assigning actions to a goal, moving a goal under a new parent, or updating the progress note of a goal.
Every part of the tree that no edit names stays unchanged, so the parts that the user has already read remain as they were.
When the batch establishes facts or rules that later batches will need, the edits also update the task notes.

The LLM occasionally makes errors that code can detect exactly, such as leaving an action unassigned or naming a goal that does not exist.
Code therefore checks the edits before committing them.
Code applies the edits to a copy of the tree, and the checks verify that (1)~every action in the batch has a goal, (2)~every goal named in the edits exists, (3)~the parent links contain no cycle, and (4)~every goal has at least one action or child goal.
If any check fails, code returns the violations to the LLM, which replies with edits that correct them, for a bounded number of rounds.

\Cref{fig:prompt} shows how the input supports these decisions in one batch of the birthday-party run.
In this batch, the agent opens a shop, buys a pair of wireless earbuds for \$80 (\act{94}), and receives the order confirmation.
The tree shows that the agent has been comparing earbud prices under the goal of buying the gift, so the LLM assigns all three actions to that goal.
The harder decision concerns the earlier wishlist check, which the tree still lists as a separate goal and which on its own does not show which goal it served.
The input supplies the missing context: the task notes record that the friend shared a wishlist in a chat, and the purpose stated before \act{94} is to buy the earbuds on that wishlist.
The LLM therefore concludes that the wishlist check was carried out to choose the gift, moves it under the goal of buying the gift, and names \act{94} as the reason.

\subsection{Subtree Consolidation}
\label{sec:consolidation}
\label{sec:step-consolidate}

Incremental update revises the tree when a new action shows that an earlier placement no longer fits, as with the wishlist check in \cref{sec:step-edit}.
Some structure, however, is not revealed by any single action.
In the birthday-party run, the agent reserved the party room early (\act{24}, \act{53}) and sent the invitations near the end (\act{105}, \act{118}), working on the cake and the gift in between.
No action links the two, so each batch has reason only to add its own part as a separate child of the task.
Only after both are done does it become clear that they serve one goal, booking the venue and inviting the guests (\cref{fig:siblings}(a)).

This reorganization is not performed within incremental update.
Each incremental update processes a single batch, whereas reorganizing part of the tree involves goals that were created across many batches.
Moreover, we observed in practice that even though incremental update allows the LLM to restructure existing goals, the LLM tends not to do so.
\sys{} therefore performs reorganization as a separate step, subtree consolidation.

Code decides when to consolidate a subtree based on two conditions.
First, the subtree has received no new actions for some time.
A subtree that is still receiving actions may continue to change, whereas a subtree without recent actions usually indicates that the agent has moved on to other work and that the evidence needed to organize it is complete.
Second, the root of the subtree has many child goals.
Such a subtree is hard for the user to read, and its child goals often include related goals that were created in different batches but never grouped together.

For each selected subtree, \sys{} makes a separate LLM call that receives the whole subtree and returns edits that regroup its goals, such as adding an intermediate goal over several related child goals or moving one goal under another.
Consolidation should change only the selected subtree, because the user may already have read the rest of the tree.
Code therefore applies checks similar to those in incremental update and additionally checks that every edit stays within the subtree.
The LLM repairs any edit that fails, and code discards the consolidation if the repair also fails.

\subsection{Goal Description}
\label{sec:goal-info}

Incremental update records a name and a short summary for each goal so that the LLM can decide where later actions belong.
Because this text is written for the LLM, it favors precision over brevity and often relies on details of the trace.
It is therefore unsuitable for the user to read.
\sys{} writes the information that the user reads in a separate step, goal description.

After each batch, goal description runs in the background in parallel with the next incremental update, so it does not delay reconstruction.
It rewrites the information only for goals that the batch created or modified, including goals changed by subtree consolidation, and leaves all other goals unchanged.
Users examine the tree while the run is still in progress, and keeping unchanged goals as they are spares them from relearning the tree each time they return to it.

We want users to understand the run through the nodes without having to consult the trace again, so each node must be understandable on its own.
Goal description follows a few rules to meet this requirement.
Each title states both the action and its object, so that its meaning does not depend on its parent.
Neither the title nor the result contains file paths, internal identifiers, or terms taken from the trace.
Titles under the same parent are distinct from one another and phrased in parallel, so that sibling goals are not confused when read side by side.
In addition, code checks that every number in a result appears in the actions or the summary of the goal, because the user cannot notice a wrong number without consulting the trace.

In addition to the title and the result, a user often requires further information about a goal, and \sys{} places this information in the detail card.
The trace records this information in a fragmented and disorderly form, so goal description must organize it into a form that the user can readily understand.
Moreover, the information that a user seeks varies from goal to goal.
For a goal that produced a file, the user is primarily concerned with the content of the file.
For a goal in which an operation failed, the user is primarily concerned with the nature of the error.

One straightforward approach is to generate every card from a fixed template, but such an approach cannot accommodate these differences.
Under a template, the LLM fills in the same fields for every goal regardless of whether they are relevant to that goal.
The resulting cards are lengthy and redundant, resembling the summaries that an LLM produces directly.
Such summaries are precisely the problem that \sys{} aims to address, as they contain so much information that the user cannot effectively extract what matters.

\sys{} therefore generates each card through a three-round interaction with the LLM.
In the first round, the LLM considers what the user most needs to know about the goal and formulates the questions that the user is most likely to ask.
Framing the task as questions helps the LLM identify the most essential information.
In the second round, the LLM answers these questions within the same conversation.
When answering, it links each statement to the actions on which the statement rests and marks the kind of evidence behind it.
In the third round, the LLM presents the answers in the form best suited to the reader.
The generation is divided into three rounds because, when required to complete the card in a single round, the LLM tends to simplify or omit parts of the work, which degrades the quality of the resulting card.

\section{Presenting the Goal Tree}
\label{sec:rendering}

\subsection{Goal and Principles}
\label{sec:render-goal}

This section describes how \sys{} presents the goal tree.
How hard information is to understand depends not only on its content but also on how it is presented, and the same information can cost a reader very different effort to extract under different presentations~\citep{larkin1987diagram}.
A good presentation organizes information in the way the reader intuitively perceives it, so that the relations within it are seen at a glance rather than worked out.
\sys{} achieves this through a presentation designed around three principles:

\begin{itemize}
  \item \textbf{Relations are conveyed by position.} When relations among items are encoded in their spatial arrangement, a reader perceives them directly, whereas relations stated in text must be searched for and assembled in memory~\citep{larkin1987diagram}. Such an encoding is unambiguous only if each visual symbol carries exactly one meaning and symbols with different meanings are clearly distinguishable~\citep{moody2009physics}.
  \item \textbf{Only exceptions stand out.} An item that differs from its surroundings in a basic visual feature, such as color or shape, is detected almost instantly regardless of how many items surround it, but only while such items are rare. When many items differ, the reader must examine them one by one~\citep{healey2012attention}.
  \item \textbf{Detail follows interest.} A reader's working memory holds only about four chunks at a time~\citep{cowan2001magical}. A reader therefore seeks information by moving from an overview to selected details~\citep{shneiderman1996eyes}, the detail shown for an item should decrease with its distance from the reader's focus~\citep{furnas1986generalized}, and the reader decides where to look next from cues to what lies behind each item~\citep{pirolli1999information}.
\end{itemize}

\subsection{Relations Shown by Position}
\label{sec:viewer}

\begin{figure}[!htb]
  \centering
  \resizebox{\textwidth}{!}{
\begin{tikzpicture}[fig, x=1cm, y=1cm,
    call/.style={font=\sffamily\fontsize{7}{8.4}\selectfont, text=ink, anchor=north west, align=left, text width=3.9cm}]

  \newcommand{\ttl}[3]{\fill[ink!55, rounded corners=0.6pt] (#1,#2) rectangle ++(#3,-0.09);}
  \newcommand{\res}[3]{\fill[rulegray, rounded corners=0.6pt] (#1,#2) rectangle ++(#3,-0.07);}

  \tmdotbg{0}{-4.35}{9.4}{0}

  \draw[tmd0] (0.2,-4.2) rectangle (9.2,-0.2);
  \fill[tmtopstripe, rounded corners=1pt] (0.22,-0.27) rectangle (9.18,-0.2);
  \ttl{0.42}{-0.45}{2.2}
  \res{0.42}{-0.66}{3.4}

  \draw[tmd1] (0.45,-4.05) rectangle (3.75,-1.05);
  \ttl{0.62}{-1.25}{1.4}
  \res{0.62}{-1.47}{2.2}
  \draw[tmdn] (0.62,-3.90) rectangle (2.05,-1.72);
  \ttl{0.74}{-1.86}{0.8}
  \res{0.74}{-2.04}{1.05}
  \foreach \y in {-2.24,-2.79,-3.34} {
    \draw[tmd1] (0.74,\y-0.44) rectangle (1.93,\y);
    \ttl{0.85}{\y-0.12}{0.6}
    \res{0.85}{\y-0.28}{0.8}
  }
  \draw[tmdn] (2.15,-3.35) rectangle (3.58,-1.72);
  \ttl{2.27}{-1.86}{0.75}
  \res{2.27}{-2.04}{1.0}
  \foreach \y in {-2.24,-2.79} {
    \draw[tmd1] (2.27,\y-0.44) rectangle (3.46,\y);
    \ttl{2.38}{\y-0.12}{0.55}
    \res{2.38}{\y-0.28}{0.8}
  }

  \draw[tmd1] (4.2,-3.95) rectangle (6.55,-1.05);
  \ttl{4.37}{-1.25}{1.2}
  \res{4.37}{-1.47}{1.7}
  \foreach \y in {-1.72,-2.48,-3.24} {
    \draw[tmdn] (4.37,\y-0.58) rectangle (6.38,\y);
    \ttl{4.52}{\y-0.16}{0.9}
    \res{4.52}{\y-0.36}{1.3}
  }

  \draw[tmd1] (7.0,-3.55) rectangle (8.95,-1.05);
  \ttl{7.17}{-1.25}{1.0}
  \res{7.17}{-1.47}{1.4}
  \draw[tmdn] (7.17,-2.30) rectangle (8.78,-1.72);
  \ttl{7.32}{-1.88}{0.8}
  \res{7.32}{-2.08}{1.1}
  \draw[tmdn] (7.17,-3.40) rectangle (8.78,-2.48);
  \ttl{7.32}{-2.64}{0.9}
  \res{7.32}{-2.84}{1.2}
  \res{7.32}{-3.02}{0.9}

  \draw[tmseq] (3.77,-1.42) -- (4.18,-1.42);

  \node at (9.2,-0.2) {\badge{tmsel}{1}};
  \node at (3.975,-1.18) {\badge{ink!75}{2}};
  \node at (7.0,-1.05) {\badge{ink!75}{3}};
  \node at (2.1,-4.05) {\badge{ink!75}{4}};
  \node at (5.375,-3.95) {\badge{ink!75}{4}};

  \begin{scope}[xshift=9.75cm]
    \node[call] at (0,-1.0)
      {\badge{tmsel}{1}\;\textbf{\tr{Enclosure shows hierarchy}{包围表示层级}}};
    \node[call] at (0,-1.6)
      {\badge{ink!75}{2}\;\textbf{\tr{Arrows show dependence}{箭头表示依赖}}};
    \node[call] at (0,-2.2)
      {\badge{ink!75}{3}\;\textbf{\tr{No dependence: start order}{无依赖时按开始先后}}};
    \node[call] at (0,-2.8)
      {\badge{ink!75}{4}\;\textbf{\tr{Space decides row or stack}{空间决定横排或竖排}}};
  \end{scope}
\end{tikzpicture}}
  \caption{Positional encoding of goal relations in the \sys{} viewer (schematic). Gray bars denote the title and result of each goal.}
  \label{fig:relations}
\end{figure}
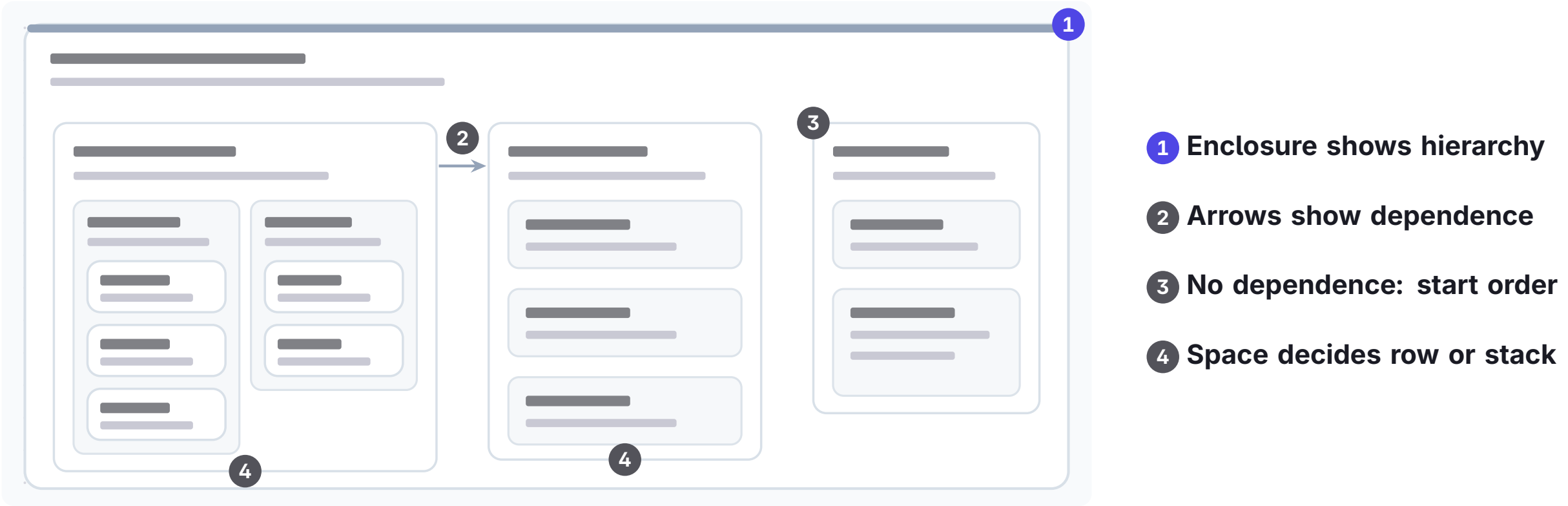

\sys{} conveys the relation between a goal and its children by enclosure.
The children of a goal are displayed inside its box, and no line connects a parent to a child (\cref{fig:relations}).
Elements enclosed in a common region are perceived as a group more strongly than elements that are merely close together or similar in appearance~\citep{palmer1992common}, so a user can tell which goal a piece of work served from the box in which it appears.
Boxes become visually lighter with depth, so that enclosure remains readable across several levels.

The relations among the children of a goal are conveyed by their arrangement.
Start times alone reveal little about these relations, because the agent often interleaves work on several children.
\sys{} therefore orders the children first by dependence.
A gray arrow links a child to a later child that uses its result, a fork or a merge appears as a branching arrow, and children joined by arrows are kept together in the order that the arrows indicate.
Only children without such relations are placed in the order in which they started.

The children of a goal can be laid out either in a row or in a stack, and which arrangement is used is decided by the available space.
\sys{} chooses the arrangement for the tree as a whole so that the screen is filled as fully as possible, without large empty areas.
It applies this with restraint, so a row is chosen only where it clearly improves the overall layout.
All children of one goal share the same arrangement, which spares the user from switching reading direction within one goal.

\subsection{Marks Only for Exceptions}
\label{sec:render-marks}

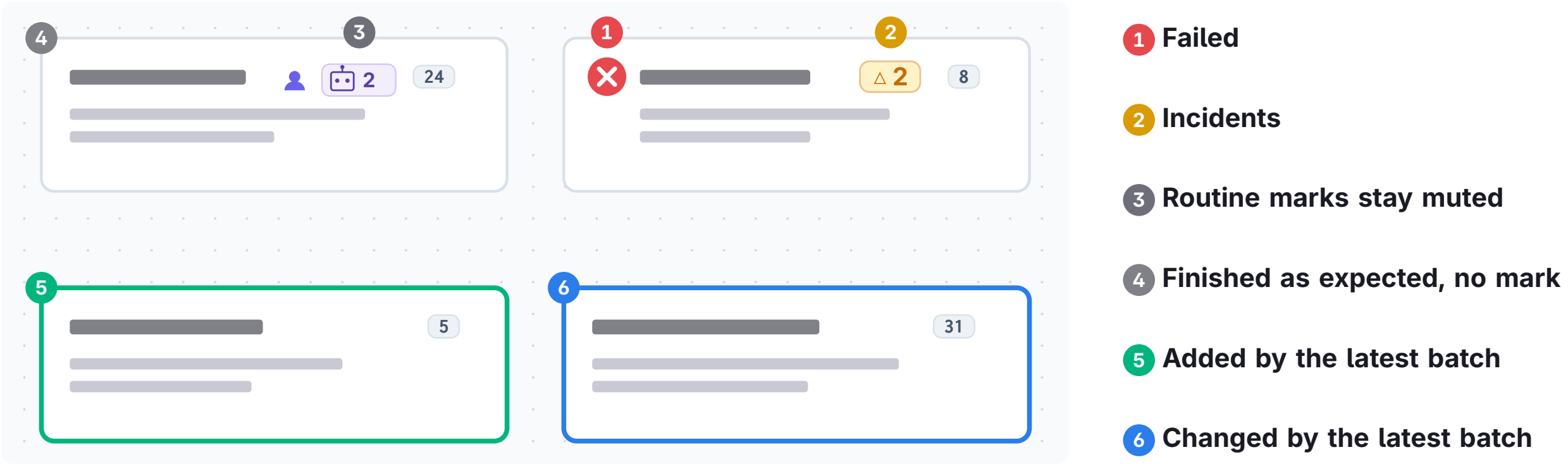
\begin{figure}[!htb]
  \centering
  \resizebox{\textwidth}{!}{
\begin{tikzpicture}[fig, x=1cm, y=1cm,
    call/.style={font=\sffamily\fontsize{7}{8.4}\selectfont, text=ink, anchor=north west, align=left, text width=3.9cm}]

  \newcommand{\ttl}[3]{\fill[ink!55, rounded corners=0.8pt] (#1,#2) rectangle ++(#3,-0.13);}
  \newcommand{\res}[3]{\fill[rulegray, rounded corners=0.8pt] (#1,#2) rectangle ++(#3,-0.10);}
  \newcommand{\chip}[3]{\node[anchor=west, fill=tmchipbg, draw=tmborder, line width=0.35pt, rounded corners=2pt, inner xsep=2.6pt, inner ysep=1.2pt, font=\ttfamily\bfseries\fontsize{5.4}{5.8}\selectfont, text=tmchipfg] at (#1,#2) {#3};}

  \begin{scope}[yshift=0.0cm]\tmdotbg{0}{-3.95}{9.4}{0.12}\end{scope}
  \begin{scope}[yshift=0.4cm]

  \draw[tmd1, line width=0.7pt] (0.35,-1.95) rectangle (4.45,-0.6);
  \ttl{0.6}{-0.88}{1.55}
  \res{0.6}{-1.22}{2.6}
  \res{0.6}{-1.42}{1.8}
  \fill[tmsel!85] (2.58,-0.94) circle (0.05);
  \fill[tmsel!85] (2.49,-1.06) arc (180:0:0.09 and 0.08) -- cycle;
  \definecolor{subbg}{HTML}{F2EEFB}\definecolor{subbd}{HTML}{D3C5F0}\definecolor{subfg}{HTML}{5B3FA3}
  \draw[draw=subbd, fill=subbg, line width=0.35pt, rounded corners=2pt] (2.82,-1.11) rectangle (3.47,-0.83);
  \draw[subfg, line width=0.45pt, rounded corners=0.6pt] (2.90,-1.06) rectangle (3.10,-0.90);
  \draw[subfg, line width=0.4pt] (3.00,-0.90) -- (3.00,-0.86);
  \fill[subfg] (3.00,-0.855) circle (0.018);
  \fill[subfg] (2.955,-0.975) circle (0.019) (3.045,-0.975) circle (0.019);
  \node[anchor=west, inner sep=0pt, font=\sffamily\bfseries\fontsize{5.4}{5.8}\selectfont, text=subfg] at (3.17,-0.97) {2};
  \chip{3.62}{-0.94}{24}

  \draw[tmd1, line width=0.7pt] (4.95,-1.95) rectangle (9.05,-0.6);
  \fill[failC] (5.33,-0.94) circle (0.17);
  \draw[white, line width=1.1pt, line cap=round] (5.26,-0.87) -- (5.40,-1.01) (5.26,-1.01) -- (5.40,-0.87);
  \ttl{5.62}{-0.88}{1.5}
  \res{5.62}{-1.22}{2.2}
  \res{5.62}{-1.42}{1.5}
  \node[anchor=west, fill=tmwarnbg, draw=tmwarnfg!45, line width=0.45pt, rounded corners=2.4pt, inner xsep=3pt, inner ysep=1.6pt, font=\sffamily\bfseries\fontsize{6.6}{7}\selectfont, text=tmwarnfg!90!black] at (7.55,-0.94) {\raisebox{0.1ex}{\scalebox{0.85}{$\triangle$}}\,2};
  \chip{8.33}{-0.94}{8}

  \draw[draw=goalC, fill=tmsurf, rounded corners=3.2pt, line width=1.2pt] (0.35,-4.15) rectangle (4.45,-2.8);
  \ttl{0.6}{-3.08}{1.7}
  \res{0.6}{-3.42}{2.4}
  \res{0.6}{-3.62}{1.6}
  \chip{3.75}{-3.14}{5}

  \draw[draw=modelC, fill=tmsurf, rounded corners=3.2pt, line width=1.2pt] (4.95,-4.15) rectangle (9.05,-2.8);
  \ttl{5.2}{-3.08}{2.0}
  \res{5.2}{-3.42}{2.7}
  \res{5.2}{-3.62}{1.9}
  \chip{8.2}{-3.14}{31}

  \node at (5.33,-0.55) {\badge{failC}{1}};
  \node at (7.83,-0.55) {\badge{consC}{2}};
  \node at (3.15,-0.55) {\badge{muted}{3}};
  \node at (0.35,-0.6) {\badge{ink!55}{4}};
  \node at (0.35,-2.8) {\badge{goalC}{5}};
  \node at (4.95,-2.8) {\badge{modelC}{6}};

  \end{scope}

  \node[call] at (9.75,0.05)
      {\badge{failC}{1}\;\textbf{\tr{Failed}{失败}}\\[11pt]
       \badge{consC}{2}\;\textbf{\tr{Incidents}{意外}}\\[11pt]
       \badge{muted}{3}\;\textbf{\tr{Routine marks stay muted}{常规标记保持低调}}\\[11pt]
       \badge{ink!55}{4}\;\textbf{\tr{Finished as expected, no mark}{按预期完成，不加标记}}\\[11pt]
       \badge{goalC}{5}\;\textbf{\tr{Added by the latest batch}{最近一批新增}}\\[11pt]
       \badge{modelC}{6}\;\textbf{\tr{Changed by the latest batch}{最近一批改动}}};
\end{tikzpicture}}
  \caption{Exception-based marking of goal boxes in the \sys{} viewer (schematic). Gray bars denote the title and result of each goal.}
  \label{fig:marks}
\end{figure}

\sys{} gives a goal a conspicuous mark only when the goal is an exception.
A failed goal carries a red cross, and a goal in which incidents occurred shows their number in amber (\cref{fig:marks}).
A goal that finished as expected carries no status mark, nor does a goal still in progress.
Most goals in a run finish as expected, so marking them would fill the screen with identical marks and bury the few exceptions among them.

The remaining information on a box is shown in small, muted marks.
A box shows how many actions it contains, whether the user sent messages during it, and whether it delegated work to a subagent.
These marks help a user decide whether to open the box but do not draw the eye.

During a live run, \sys{} marks the goals that the latest batch changed.
A new goal appears with a green outline, a goal whose title, result, or status changed receives a blue outline (\cref{fig:marks}), a moved goal slides from its old position to its new one, and a removed goal fades out.
Each batch changes only a few goals, so these marks remain rare and show at a glance what the batch changed.
They remain until the next batch and disappear when the run ends, so a finished tree carries none of them.

\subsection{Detail Follows Interest}
\label{sec:folding-view}

\begin{figure}[!htb]
  \centering
  \resizebox{\textwidth}{!}{
\begin{tikzpicture}[fig, x=1cm, y=1cm,
    call/.style={font=\sffamily\fontsize{7}{8.4}\selectfont, text=ink, anchor=north west, align=left, text width=3.5cm, execute at begin node={\hyphenpenalty=10000\exhyphenpenalty=10000}}]

  \newcommand{\ttl}[3]{\fill[ink!55, rounded corners=0.8pt] (#1,#2) rectangle ++(#3,-0.13);}
  \newcommand{\res}[3]{\fill[rulegray, rounded corners=0.8pt] (#1,#2) rectangle ++(#3,-0.10);}
  \newcommand{\sumln}[3]{\fill[ink!28, rounded corners=0.8pt] (#1,#2) rectangle ++(#3,-0.09);}
  \newcommand{\faint}[3]{\fill[rulegray!65, rounded corners=0.8pt] (#1,#2) rectangle ++(#3,-0.08);}
  \newcommand{\chopen}[2]{\draw[muted, line width=0.6pt, line cap=round, line join=round] (#1-0.06,#2+0.03) -- (#1,#2-0.03) -- (#1+0.06,#2+0.03);}
  \newcommand{\chshut}[2]{\draw[muted, line width=0.6pt, line cap=round, line join=round] (#1-0.03,#2+0.06) -- (#1+0.03,#2) -- (#1-0.03,#2-0.06);}
  \newcommand{\openhead}[4]{%
    \chopen{#1+0.2}{#2-0.28}
    \ttl{#1+0.37}{#2-0.22}{#3}
    \res{#1+0.37}{#2-0.5}{#4}}
  \newcommand{\folded}[5]{%
    \chshut{#1+0.2}{#2-0.26}
    \ttl{#1+0.33}{#2-0.2}{#4}
    \res{#1+0.33}{#2-0.48}{#5}
    \draw[tmfoldbar] (#1+0.2,#2-0.68) rectangle (#3-0.2,#2-0.8);}
  \newcommand{\actrow}[3]{%
    \node[anchor=west, fill=tmchipbg, draw=tmborder, line width=0.35pt, rounded corners=1.8pt, inner xsep=2pt, inner ysep=0.8pt, font=\ttfamily\bfseries\fontsize{5}{5.4}\selectfont, text=tmchipfg] at (7.62,#1) {\##2};
    \faint{8.2}{#1+0.04}{#3}}

  \tmdotbg{0}{-5.15}{7.2}{0.0}

  \draw[tmd0] (0.25,-0.22) rectangle (6.95,-4.93);
  \openhead{0.25}{-0.22}{2.0}{3.1}

  \draw[tmd1] (0.5,-0.95) rectangle (6.7,-2.86);
  \openhead{0.5}{-0.95}{1.7}{2.7}
  \draw[tmselbox] (0.75,-1.68) rectangle (3.5,-2.62);
  \folded{0.75}{-1.68}{3.5}{1.2}{1.8}
  \draw[tmdn] (3.75,-1.68) rectangle (6.45,-2.62);
  \folded{3.75}{-1.68}{6.45}{1.4}{2.0}

  \draw[tmd1] (0.5,-3.06) rectangle (6.7,-4.7);
  \openhead{0.5}{-3.06}{1.5}{2.4}
  \draw[tmdn] (0.75,-3.79) rectangle (3.0,-4.47);
  \chshut{0.95}{-4.05}
  \ttl{1.08}{-3.99}{1.0}
  \res{1.08}{-4.25}{1.6}
  \draw[tmfoldbar] (0.95,-4.42) rectangle (2.8,-4.32);
  \draw[draw=modelC, fill=tmsurf, rounded corners=2.6pt, line width=1.15pt] (3.25,-3.79) rectangle (6.45,-4.47);
  \ttl{3.45}{-3.99}{1.4}
  \res{3.45}{-4.25}{2.3}

  \draw[uicard] (7.45,-0.22) rectangle (11.3,-4.55);
  \fill[ink!62, rounded corners=0.8pt] (7.68,-0.44) rectangle ++(1.7,-0.16);
  \res{7.68}{-0.8}{2.9}
  \sumln{7.68}{-1.14}{3.35}
  \sumln{7.68}{-1.34}{3.15}
  \sumln{7.68}{-1.54}{2.3}
  \node[anchor=west, fill=tmwarnbg, draw=tmwarnfg!45, line width=0.45pt, rounded corners=2.2pt, inner xsep=2.4pt, inner ysep=1.2pt, font=\sffamily\bfseries\fontsize{5.6}{6}\selectfont, text=tmwarnfg!90!black] at (7.62,-1.94) {\raisebox{0.1ex}{\scalebox{0.85}{$\triangle$}}};
  \sumln{8.08}{-1.9}{2.5}
  \sumln{8.08}{-2.1}{1.6}
  \draw[tmborder, line width=0.5pt] (7.62,-2.5) -- (11.13,-2.5);
  \actrow{-2.82}{12}{2.3}
  \actrow{-3.18}{13}{1.7}
  \actrow{-3.54}{27}{2.6}
  \actrow{-3.90}{41}{2.0}
  \actrow{-4.26}{42}{1.4}

  \node at (3.75,-1.68) {\badge{ink!55}{1}};
  \node at (0.5,-3.06) {\badge{modelC}{2}};
  \node at (0.75,-1.68) {\badge{tmsel}{3}};
  \node at (7.45,-0.22) {\badge{tmsel}{3}};
  \node at (7.45,-2.5) {\badge{muted}{4}};

  \node[call] at (11.8,-0.12)
      {\badge{ink!55}{1}\;\textbf{\tr{Folded by default}{默认折叠}}\\[11pt]
       \badge{modelC}{2}\;\textbf{\tr{Opened where the latest batch changed}{最近一批改动处展开}}\\[11pt]
       \badge{tmsel}{3}\;\textbf{\tr{Detail view of a goal, summary first}{目标的详情页面，总结在前}}\\[11pt]
       \badge{muted}{4}\;\textbf{\tr{Checking information at the bottom}{核对信息放在底部}}};
\end{tikzpicture}}
  \caption{Interest-driven disclosure of detail in the \sys{} viewer (schematic). Gray bars denote text.}
  \label{fig:detail}
\end{figure}
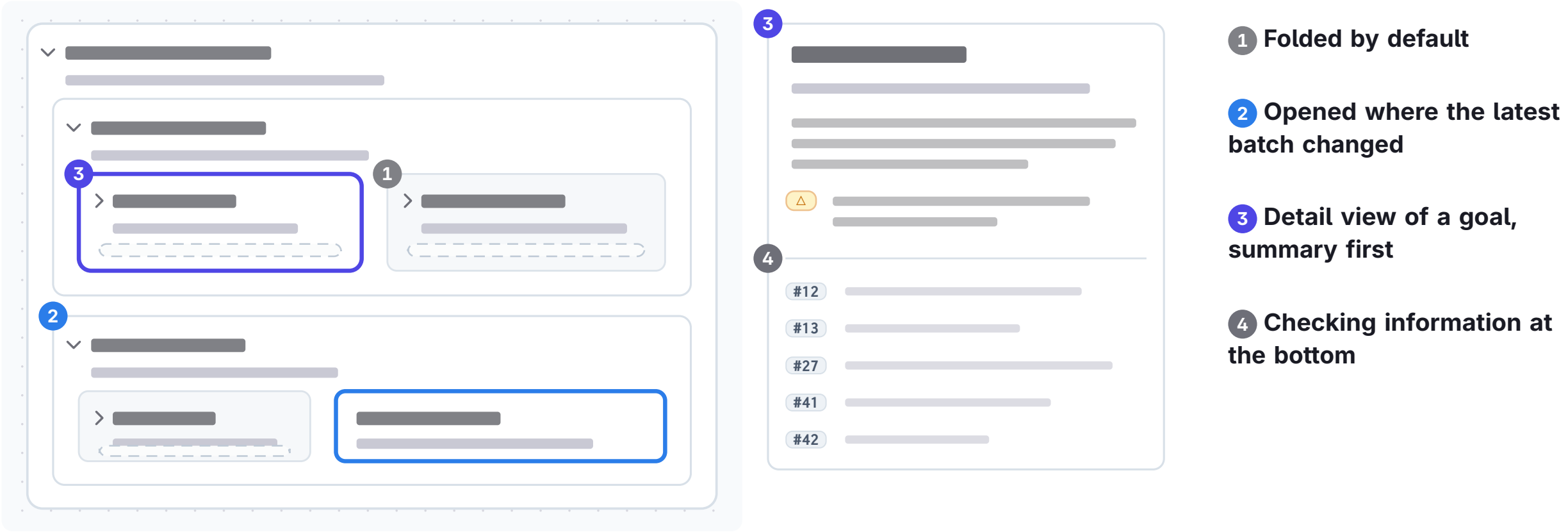

\sys{} folds most of the tree by default.
Initially it opens only as many goals as the screen can display at reading size, giving priority to large goals and to goals that contain failures or incidents, so a user first sees an overview of the run.
A folded goal appears as a single box, and its children are displayed only when the user opens it (\cref{fig:detail}).
During a live run, \sys{} also opens the goals that the latest batch changed, so that the progress of the run stays visible.
The user's own choices of which goals to open or fold take precedence over these automatic choices.
Folding changes only what is displayed and never the tree itself.

Detailed information about a goal is presented only when a user needs it.
A box shows only a short title and a one-line result, from which a user can judge whether the goal deserves a closer look and, if so, open its detail view.
The detail view first presents the information that \sys{} has summarized, namely the result of the goal, an overview of its work, and the incidents that occurred in it.
Information needed only for verification, such as the actions of the goal and their numbers in the trace, is placed at the end of the detail view.
Each action leads to its raw record in the trace, including the time at which it occurred, so that the summary can be verified against what the agent actually did.

\providecommand{\tbd}[1]{\textcolor{red}{\textbf{[TBD: #1]}}}

\section[User Study]{User Study: Helpfulness of Goal Trees and Comparison of LLMs}
\label{sec:practice}
\label{sec:arena}

Two observations made during the development of \sys{} determined how it should be evaluated.
First, LLMs proved unreliable judges of comprehensibility.
Given two goal trees of the same run, one of which a person would readily find easier to understand, even strong models often failed to identify the better one.
An LLM therefore cannot stand in for human raters on this task, as it commonly does in the evaluation of LLM outputs~\citep{zheng2023judging}; whether a tree is comprehensible must be judged by people.
Second, the result depends strongly on the LLM that runs \sys{}.
In \sys{}, code only prepares the input and checks the output, while every judgment about goals is made by the LLM: which goal each action served, when a new goal begins, how a flat subtree should be regrouped, and how each goal should be named.
Applied to the same trace, the same workflow run with different LLMs produced trees of markedly different quality.

We therefore conducted a user study to investigate three research questions:
\begin{itemize}
  \item \textbf{RQ1.} Do the goal trees reconstructed by \sys{} help people understand what an agent did?
  \item \textbf{RQ2.} Which LLMs reconstruct the best goal trees?
  \item \textbf{RQ3.} What kind of goal tree is likely to be better?
\end{itemize}

The study takes the form of a blind pairwise preference study conducted in the field.
Participants compared two goal trees reconstructed from their own sessions by two anonymous LLMs, chose the better one, and judged whether each tree helped them understand the session.

\subsection{Experimental Setup}
\label{sec:arena-setup}

\paragraph{Participants and sessions.}
Fourteen participants who use agents in their daily work took part in the study.
Each participant contributed agent sessions from their own work.
Each session is judged by the person who ran it, because only that person knows what the run was meant to achieve and can tell whether a tree reflects it.
The study admits sessions of 100 to 1,000 actions.

\paragraph{Conditions.}
The conditions of the study are six LLMs: Claude Opus 5.5, Claude Sonnet 5.5, GPT-6.1 Sol, Gemini 4 Carbon, DeepSeek V4.1 Flash, and GLM-5.3.
Every LLM runs the same workflow (\cref{sec:reconstruction}) with the same prompts, so only the model behind the LLM calls changes.
The LLM under test performs incremental update and subtree consolidation and writes the title and result of each goal, which together determine the structure of the tree and the text that a reader sees first.

\paragraph{Procedure.}
Each trial compares two LLMs on one session.
After a participant uploads a session, the system draws two of the six LLMs and reconstructs the session once with each, and neither tree changes after reconstruction finishes.
The participant then judges the two trees blind.
The trees appear as A and B, the LLMs are assigned to the two positions at random, and no model name, runtime, or token count is shown.
The participant must open both trees before submitting a judgment.
A session can be judged in several trials, each comparing a different pair of LLMs.

\paragraph{Questions.}
Each trial asks two required questions, one for RQ1 and one for RQ2.
For RQ1, the participant answers, for each tree, ``Compared with reading the session's transcript, did this tree make it easier to understand what the agent did?'' with yes or no.
For RQ2, the participant answers ``Which tree better helps you understand what the agent did in this session?'' by choosing one of the two trees.
Ties are not allowed, so every trial yields one preference vote, and these votes are the data from which we rank the LLMs.

\paragraph{Analysis.}
For RQ1, we use the helpful rate as the measure.
The helpful rate of an LLM is the share of its judged trees that were judged helpful.
We express the uncertainty of each rate with a Wilson interval~\citep{wilson1927probable}, which is designed for proportions and remains reliable when a rate is close to 100\%.

For RQ2, we rank the LLMs.
Because the pairs of LLMs were compared different numbers of times, their win rates cannot be compared directly: the win rate of an LLM that met strong opponents more often would be underestimated.
We therefore rank the LLMs with the Bradley--Terry model~\citep{bradley1952rank}.
The model assigns each LLM a score; the larger the gap between the scores of two LLMs, the more likely the tree of the higher-scored LLM is to be preferred.
The model estimates the scores from all the votes and takes into account the strength of each LLM's opponents.
We convert the scores to Elo ratings, on which a gap of 100 points means that the higher-rated LLM is preferred with a probability of about 64\%.

We compute the uncertainty of the Elo ratings by participant.
Because a few participants contributed most of the votes, the results could be influenced by the preferences of individual participants.
We therefore simulate rerunning the study with a different group of participants: we draw 14 participants at random with replacement from the 14 who took part and recompute the ratings from the votes of the drawn participants.
We repeat this process 2,000 times and take the middle 95\% of the results as the confidence interval.
A narrower interval indicates that the results depend less on who took part.

For RQ3, we analyze the structure of the trees.
We measure four features of each tree: the number of goals per 100 actions, the number of levels, the share of actions held directly by the goal with the most actions, and the average length of the titles and results.
Because the two trees in a vote come from the same session, they can be compared directly.
We count how often the winning tree has the higher value of each feature and examine how the helpful rate varies with each feature.

\subsection{Results}
\label{sec:arena-results}

\begin{figure}[!h]
  \centering
  \resizebox{\textwidth}{!}{
\newif\ifarenaplaceholder
\arenaplaceholderfalse
\def\arenadata{%
  1/GPT-6.1 Sol/1122/1084/1246/0.920/0.868/0.953,
  2/Gemini 4 Carbon/1072/1012/1106/0.840/0.775/0.888,
  3/Claude Opus 5.5/1070/1012/1146/0.893/0.835/0.932,
  4/Claude Sonnet 5.5/926/841/992/0.705/0.629/0.771,
  5/DeepSeek V4.1 Flash/906/860/988/0.696/0.621/0.763,
  6/GLM-5.3/904/805/934/0.656/0.577/0.727}
\def\arenaall{0.787}
\def\elomin{780}\def\elomax{1280}
\def\helpmin{0.55}\def\helpmax{1.0}

\begin{tikzpicture}[fig, x=1cm, y=1cm]
  \def\hx(#1){4.3+((#1)-\helpmin)/(\helpmax-\helpmin)*4.8}
  \def\ex(#1){10.5+((#1)-\elomin)/(\elomax-\elomin)*4.8}
  \def\rowh{0.66}
  \def\bot{-6.5*\rowh}
  \colorlet{ink}{fInk}\colorlet{muted}{fMuted}\colorlet{rulegray}{fHair}
  \fill[fpanel] (-0.15,0.62) rectangle (16.35,{\bot-0.78});

  \foreach \i in {1,3,5} {
    \fill[white, rounded corners=2pt] (0,{-(\i-0.5)*\rowh}) rectangle (16.2,{-(\i+0.5)*\rowh});
  }

  \node[font=\sffamily\bfseries\footnotesize, anchor=south] at (6.7,0.1) {\tr{Helpful rate (95\% CI)}{有帮助率（95\% 置信区间）}};
  \node[font=\sffamily\bfseries\footnotesize, anchor=south] at (12.9,0.1) {\tr{Elo (95\% CI)}{Elo（95\% 置信区间）}};

  \foreach \v in {800,900,1000,1100,1200} {
    \draw[rulegray, line width=0.35pt] ({\ex(\v)},0.05) -- ({\ex(\v)},{\bot});
    \node[font=\sffamily\scriptsize, text=muted, anchor=north] at ({\ex(\v)},{\bot}) {\v};
  }
  \foreach \v/\lab in {0.6/60\%,0.7/70\%,0.8/80\%,0.9/90\%,1.0/100\%} {
    \draw[rulegray, line width=0.35pt] ({\hx(\v)},0.05) -- ({\hx(\v)},{\bot});
    \node[font=\sffamily\scriptsize, text=muted, anchor=north] at ({\hx(\v)},{\bot}) {\lab};
  }

  \draw[muted, densely dotted, line width=0.6pt] (0.2,{-3.5*\rowh}) -- (16.0,{-3.5*\rowh});

  \draw[goalC!70, dashed, line width=0.6pt] ({\hx(\arenaall)},0.05) -- ({\hx(\arenaall)},{\bot});
  \node[font=\sffamily\scriptsize, text=goalC!80!black, anchor=north, inner sep=2pt] at ({\hx(\arenaall)},{\bot-0.36}) {\tr{overall 78.7\%}{总体 78.7\%}};

  \foreach \r/\name/\elo/\elolo/\elohi/\h/\hlo/\hhi in \arenadata {
    \pgfmathsetmacro{\y}{-\r*\rowh}
    \node[anchor=west, font=\sffamily\footnotesize\bfseries, text=ink, inner sep=0pt] at (0.25,\y) {\r};
    \node[anchor=west, font=\sffamily\footnotesize, text=ink, inner sep=0pt] at (0.65,\y) {\name};
    \draw[modelC!70, line width=1pt] ({\ex(\elolo)},\y) -- ({\ex(\elohi)},\y);
    \fill[modelC] ({\ex(\elo)},\y) circle (2.3pt);
    \node[font=\sffamily\scriptsize, text=muted, anchor=west, inner sep=0pt] at (15.5,\y) {\elo};
    \draw[goalC!70, line width=1pt] ({\hx(\hlo)},\y) -- ({\hx(\hhi)},\y);
    \fill[goalC] ({\hx(\h)},\y) circle (2.3pt);
    \pgfmathsetmacro{\hp}{round(\h*1000)/10}
    \node[font=\sffamily\scriptsize, text=muted, anchor=west, inner sep=0pt] at (9.3,\y) {\pgfmathprintnumber[fixed,fixed zerofill,precision=1,assume math mode=true]{\hp}\%};
  }

  \ifarenaplaceholder
    \node[text=failC!45, font=\sffamily\bfseries\Large, rotate=8] at (9.8,{-3.5*\rowh}) {\tr{PLACEHOLDER DATA}{示意数据}};
  \fi
\end{tikzpicture}}
  \caption{Helpfulness and preference ratings of goal trees reconstructed by six LLMs, sorted by Elo rating. Left: helpful rate, the share of each LLM's trees that participants judged helpful; the dashed line marks the overall rate across all 948 trees. Right: Elo ratings fitted from the pairwise preference votes. Bars show 95\% confidence intervals, and the dotted line separates the two clusters of LLMs.}
  \label{fig:arena-results}
\end{figure}
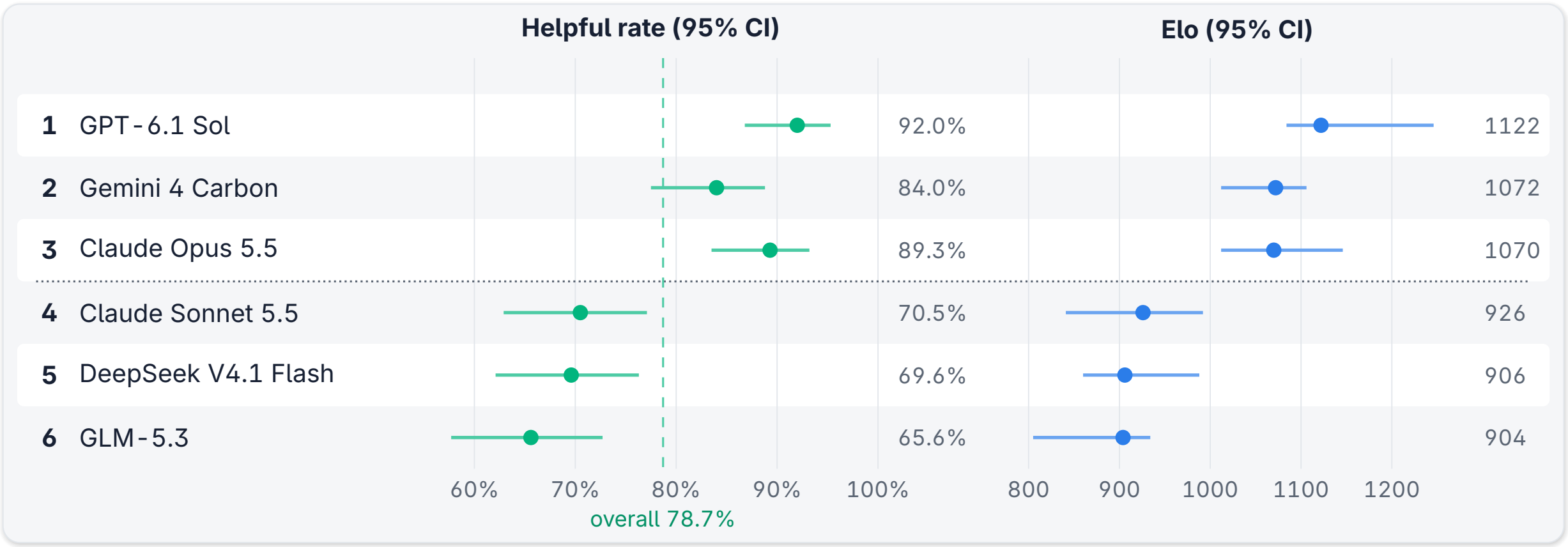

The study collected 474 votes from the 14 participants on 142 distinct sessions.
The sessions range from 100 to 968 actions, with a median of 225, and each session was judged in a median of three trials.
\Cref{fig:arena-results} summarizes the results for RQ1 and RQ2.

\subsubsection{RQ1: Do the goal trees reconstructed by \sys{} help people understand what an agent did?}
\label{sec:arena-rq1}

The left panel of \cref{fig:arena-results} shows, for each LLM, the share of its trees that participants found helpful.
Over all 948 trees, participants found that 78.7\% made it easier to understand what the agent did than reading the transcript (95\% CI 76.0--81.2\%), as marked by the dashed line.
The helpful rate depends on the LLM that reconstructed the tree.
It is 84.0--92.0\% for GPT-6.1 Sol, Claude Opus 5.5, and Gemini 4 Carbon, and 65.6--70.5\% for the other three LLMs.
Even with the lowest-rated LLM, about two in three trees helped.

The helpful rate also rises with session length.
It is 74.2\% for sessions of up to 220 actions, 81.1\% for sessions of 221 to 450 actions, and 86.8\% for longer sessions.
This is consistent with the transcript of a longer session being harder to review, which leaves more room for a tree to help.

We therefore conclude that the goal trees reconstructed by \sys{} do help people understand what an agent did, and that they help more as sessions grow longer.

\subsubsection{RQ2: Which LLMs reconstruct the best goal trees?}
\label{sec:arena-rq2}

The right panel of \cref{fig:arena-results} shows the Elo rating of each LLM, fitted from the preference votes.
Viewed as a whole, the ratings form two clusters, separated by the dotted line.
GPT-6.1 Sol, Gemini 4 Carbon, and Claude Opus 5.5 lie within 52 points of one another (1070--1122), and Claude Sonnet 5.5, DeepSeek V4.1 Flash, and GLM-5.3 lie within 22 points of one another (904--926).
Even the two closest LLMs across the clusters, Claude Opus 5.5 and Claude Sonnet 5.5, are 144 points apart.

The gap between the clusters is large and does not depend on who took part.
In 98.4\% of the resampled studies, each LLM of the first cluster is rated above each LLM of the second.
The two clusters differ by 176 Elo points on average (95\% CI 140--259), which corresponds to a preference probability of about 73\%.
The votes agree with this estimate: the first cluster won 194 of the 265 trials between the clusters (73.2\%), and it won the majority in each of the nine pairings across the clusters.

Within each cluster, by contrast, the LLMs cannot be separated.
GPT-6.1 Sol and Claude Opus 5.5 each won 17 of their 34 trials against each other, and DeepSeek V4.1 Flash and GLM-5.3 each won 18 of their 36.

We therefore conclude that GPT-6.1 Sol, Gemini 4 Carbon, and Claude Opus 5.5 reconstruct better goal trees than the other three LLMs.
The three are close to one another, however, and which of them produces the better tree may depend largely on the particular session.

\subsubsection{RQ3: What kind of goal tree is likely to be better?}
\label{sec:arena-rq3}

We also sought statistical regularities in the goal trees that people find easier to understand.
To this end, we compared the trees on the four features defined in \cref{sec:arena-setup}: the number of goals per 100 actions, the number of levels, the share of actions that the largest goal holds directly, and the length of titles and results.

The first regularity is that people prefer trees with more goals.
In 71\% of the votes, the preferred tree has more goals than the other.
The helpful rate shows the same trend: it is 57.2\% for trees with fewer than eight goals per 100 actions, and 95.6\% for trees with 24 to 40.
We believe the reason is that, in most cases, more goals let a tree show more of the session's details, so readers find that it gives them a more complete picture of what the agent did.

The second regularity is that people prefer more hierarchical trees.
Trees with fewer than three levels are found helpful 53\% of the time, against 91\% for trees with seven or more.
Conversely, when a single goal directly holds more than half of the actions, so that much of the session sits under it as a flat list, only 37.5\% of the trees are found helpful, against 90.3\% when no goal directly holds more than a tenth of them.
We believe a hierarchical tree helps readers abstract: they can grasp the session at a higher level and descend only where they need detail.
In a very flat tree, by contrast, readers must spend their own effort grouping the actions into goals.

The length of titles and results, by contrast, shows no clear effect: between two LLMs of the same cluster, the preferred tree has the longer text in only about half of the votes.
We believe there is no simple relation between length and ease of understanding.
In some sessions a concise title is easier to understand, and in others a more detailed one is.

We therefore believe that a good goal tree has three properties.
First, it arranges its goals into a reasonable hierarchy of levels.
Second, it covers the whole task comprehensively, with enough goals to show the details of the session.
Third, its titles are easy to understand, whether they are concise or detailed.
Because this analysis is correlational, these properties are associations observed in the votes rather than proven causes.
The study also observed no tree with more than about 40 goals per 100 actions, so it cannot tell at what point finer division stops helping.

\subsection{Reliability of the Results}
\label{sec:arena-reliability}

The study was conducted in the field, so the participants, the sessions, and the order of trials were not controlled.
To ensure that the results reflect the quality of the trees rather than how the votes were collected, we checked them from four angles.

We first checked whether the two answers in each trial are consistent, that is, whether any participant preferred a tree that they had marked unhelpful over one that they had marked helpful.
This never happened.
In 62.2\% of the trials both trees were marked helpful, in 4.9\% neither was, and in the remaining 32.9\% only the preferred tree was.
A preference picks either the better of two helpful trees or the only helpful one, and the conclusions of RQ1 and RQ2 are consistent.

We then checked whether the results depend on a few participants.
The participant who contributed the most votes cast 52.3\% of them.
After removing these votes, the overall helpful rate is 77.2\%, the two clusters stay the same, and the first cluster still wins 74.4\% of the trials between the clusters.
We also examined each participant's votes separately: 12 of the 14 participants favored the first cluster in the trials between the clusters, and the remaining two had only nine and four such trials.
Finally, we removed each participant in turn, and the two clusters stayed unchanged every time.

Next, we checked whether the results hold on different parts of the data.
We randomly split the sessions into two halves 300 times, and in every split the two clusters appear in both halves.
We also followed the results as the votes accumulated in the order they were cast, and the two clusters are already present after the first 50 votes.
When we grouped the sessions by length, the first cluster won most of the trials between the clusters in short, medium, and long sessions alike, at 76.0\%, 72.7\%, and 65.9\% respectively.

Last, we checked whether the procedure of the study biased the results.
The two trees in each trial were assigned to positions A and B at random, and the tree in position A won 47.5\% of the trials (95\% CI 43.0--52.0\%), so the position of a tree did not sway the choice.
In addition, the system drew a pair of LLMs more often when the order of the two was still uncertain, so some pairs were compared more often than others.
We reweighted each vote by the inverse of the probability that its pair was drawn and recomputed the ratings; no Elo rating changed by more than 7 points, and both clusters stayed intact.

Taken together, these checks indicate that the answers to RQ1 and RQ2 do not hinge on particular participants, particular sessions, or the way trials were assigned, which to some extent supports the reliability of our results.
\section{Future Work}
\label{sec:future}
\label{sec:discussion}

This report presents an initial exploration of agent comprehensibility, and several directions remain open.
We outline some possible directions below.

\paragraph{Automatic evaluation of goal trees.}
The understandability of a goal tree can currently be assessed only through human judgment, which precludes standardized and automated evaluation.
A central step toward such evaluation is to align model judgments of understandability with those of people, since the two need not coincide.
Human preference data, such as the votes collected in this study, provide a natural basis for this alignment.
A model judge that agrees with people could replace human annotators in pairwise comparisons such as ours.
This would enable continuous, large-scale evaluation of LLMs and reconstruction methods, in the same way that pairwise human votes and model judges are used to evaluate general-purpose LLMs at scale~\citep{zheng2023judging,chiang2024chatbot}.

\paragraph{Reconstruction with a broader range of LLMs.}
Our study shows that only a small number of frontier LLMs currently reconstruct goal trees that people clearly prefer.
Because cost and deployment constraints, such as the need to run models locally, often rule out these LLMs, improving the ability of other LLMs, including smaller and open models, to interpret agent runs and reconstruct goal trees is an important direction.
The automatic evaluation outlined above would also make progress in this direction measurable.

\paragraph{Goal-aware agent logs.}
Part of the difficulty of reconstruction stems from the fact that agent logs record only operations, leaving the goal behind each action to be inferred post hoc.
Logs in which agents explicitly mark the goal or step that each action serves would reduce the inference required and could improve the accuracy of the resulting trees.

\paragraph{Incorporating the rationale behind agent behavior.}
The goal tree currently organizes the agent's behavior, that is, what the agent did.
Critical moments in a run, such as errors and anomalous behavior, are therefore conveyed primarily through the actions themselves.
Incorporating the rationale behind the agent's behavior would allow readers to understand not only what the agent did but also why, and would make such errors and anomalies more salient.
However, rationale and behavior need not share the same structure, and integrating the former may compromise the clarity of the tree.
How to incorporate rationale while preserving a coherent structure remains an open question.

\paragraph{Integration into agent harnesses.}
Because \sys{} constructs the goal tree incrementally, it could be integrated into agent harnesses to replace the raw output of a running agent with a goal tree that evolves as the agent works.
Such integration would allow users to monitor a long-horizon agent at the level of goals rather than through opaque logs, to detect deviations from the intended course early, and thus to maintain better control over the agent during execution.

\section{Conclusion}
\label{sec:conclusion}

As LLM agents take on longer tasks with less supervision, people need to understand what a run actually did, not only whether its final result looks right.
This report called this need agent comprehensibility and argued that its main obstacle is structural.
A trace records every action that the agent executed but not the goals that those actions served, so a reviewer must assemble scattered actions into lines of work on their own.
We proposed the goal tree to supply this structure.
Grounded in how people perceive purposeful activity, it attaches each action to the goal it served and each goal to the larger goal it served, and it records for every goal what it set out to do and what it produced.

\sys{} reconstructs goal trees from unmodified agent logs while the agent runs.
The LLM makes every judgment about goals, while code prepares its input, checks its edits, and decides when a subtree that has stopped growing should be regrouped.
The viewer conveys the structure of the tree by enclosure, reserves conspicuous marks for exceptions, and links each statement back to the raw actions.

The user study suggests that goal trees help in practice.
Participants found most trees helpful, and found them more helpful on longer sessions, where reading the transcript is hardest.
The quality of a tree, however, depends strongly on the LLM that reconstructs it: only three of the six LLMs produced trees that participants clearly preferred, and the preferred trees tended to have more goals arranged in more levels.
Because comprehensibility can currently be judged only by people, and because only a few frontier LLMs reconstruct good trees, automatic evaluation and reconstruction with a broader range of LLMs are natural next steps (\cref{sec:future}).
More broadly, we hope that goal trees will let people oversee long-running agents through the work they did rather than through their raw logs.

\bibliographystyle{acl_natbib}
\bibliography{refs}

\clearpage
\appendix
\section{Edit Operations and Checks}
\label{app:ops}

In each batch, the LLM call in incremental update returns its edits as a list of JSON operations drawn from a fixed set of fifteen (\cref{tab:ops}).
Code applies the operations in order to a copy of the tree and commits them only if the following checks pass.
Checks (1)--(4) apply to every batch (\cref{sec:step-edit}), and check (5) applies only to subtree consolidation (\cref{sec:consolidation}):
(1)~every action in the batch is assigned to a goal or a rule;
(2)~every goal named in the operations exists;
(3)~the parent links contain no cycle;
(4)~every goal has at least one action or child goal; and
(5)~no goal or action assignment outside the selected subtree is added, removed, or changed.

\begin{table}[H]
\centering\small
\begin{tabularx}{\columnwidth}{l>{\raggedright\arraybackslash}X}
\wbtoprule
\headrow \thead{Operation} & \thead{Role} \\
\wbmidrule
\multicolumn{2}{l}{\textit{\color{muted}Goals and action assignments}} \\
\op{label}    & Assign actions to a goal or a rule; optionally mark the assignment \texttt{pending} and note the evidence it awaits. \\
\op{add}      & Create a goal or a rule, with its parent, working name, summary, progress note, and quoted evidence. \\
\op{set}      & Update a field of an existing goal: working name, summary, progress note, parent, status (\texttt{active}, \texttt{unknown}/ended, \texttt{failed}, \texttt{abandoned}), or \texttt{side}. \\
\op{merge}    & Merge one goal into another, moving its actions, child goals, and list fields before removing it. \\
\op{delete}   & Remove a goal that has no remaining actions or child goals. \\
\wbmidrule
\multicolumn{2}{l}{\textit{\color{muted}List fields}} \\
\op{push}     & Append items to \texttt{requires}, \texttt{incidents}, \texttt{skipped}, or \texttt{evidence}. \\
\op{drop}     & Remove items from a list field by index. \\
\op{move}     & Move list items from one goal to another without rewriting them. \\
\wbmidrule
\multicolumn{2}{l}{\textit{\color{muted}Sibling order, open questions, and revisions}} \\
\op{order}    & Record that one sibling goal precedes another, with a brief reason. \\
\op{unorder}  & Remove such a precedence. \\
\op{uncertain}& Record an open question about the structure, with the chosen and the alternative reading, for later review. \\
\op{resolve}  & Mark a recorded question as settled. \\
\op{change}   & Record a revision of the structure together with the action that prompted it. \\
\wbmidrule
\multicolumn{2}{l}{\textit{\color{muted}Folding and task notes}} \\
\op{reopen}   & Request that a folded branch be presented in full in the next batch. \\
\op{brief}    & Update the task notes. \\
\wbbottomrule
\end{tabularx}
\caption{The fifteen edit operations, grouped into four categories.}
\label{tab:ops}
\end{table}

\clearpage
\section{System Hyperparameters}
\label{app:hyperparams}

\Cref{tab:hyperparams} lists the default thresholds of \sys{}, which were used for all sessions in the user study (\cref{sec:practice}).

\begin{table}[H]
\centering\small
\begin{tabularx}{\columnwidth}{>{\raggedright\arraybackslash}p{0.26\textwidth}>{\raggedright\arraybackslash}p{0.18\textwidth}>{\raggedright\arraybackslash}X}
\wbtoprule
\headrow \thead{Parameter} & \thead{Default} & \thead{Role} \\
\wbmidrule
Batch size & 22--34 actions & Once a batch reaches a size within this range, it is closed at the next natural boundary (\cref{sec:prep}). \\
Recent-branch window & 36 actions & Branches advanced within this window, together with their ancestors, are presented in full; the others are condensed to their titles and statuses (\cref{sec:step-edit}). \\
Task folding window & 60 actions & Once a newer task is under way, an earlier task that has received no actions within this window is condensed to one line. \\
Pending-assignment limit & 40 actions & A \texttt{pending} assignment that no later batch has confirmed or corrected within this window stays where it is. \\
Repair rounds & 2 rounds & Maximum number of rounds in which the LLM corrects edits that fail the checks. \\
Minimum subtree size for consolidation & $\ge 22$ actions & Smaller subtrees are not consolidated. \\
Child-goal threshold for consolidation & $\ge 6$ child goals & A subtree without recent actions whose root has at least this many child goals is consolidated (\cref{sec:consolidation}). \\
Viewer display budget & 24--150 blocks & Scales the number of goals opened by default to the screen size; a list of more than 8 sibling goals collapses its middle part (\cref{sec:folding-view}). \\
\wbbottomrule
\end{tabularx}
\caption{Default thresholds of \sys{}, used for all sessions in the user study.}
\label{tab:hyperparams}
\end{table}

\end{document}